\pdfoutput=1
\documentclass[lettersize,journal]{IEEEtran}

\usepackage{newtxtext,newtxmath}
\usepackage{amsmath,amsfonts}
\usepackage{graphicx}
\usepackage{array}
\usepackage{booktabs}
\usepackage{multirow}
\usepackage{stfloats}
\usepackage{xcolor}
\usepackage{algorithm}
\usepackage{algpseudocode}
\usepackage{cite}
\usepackage{url}
\usepackage{hyperref}
\usepackage{placeins}
\usepackage{balance}
\newcommand{\best}[1]{\textbf{#1}}
\newcommand{\second}[1]{\underline{#1}}

\begin{document}

\title{SurfInst-GS: Surface-Aligned Contrastive Instance Gaussian Splatting SLAM with Lightweight Semantic Purification and Multi-Plane Editing}

\author{Zhenzhong Cao, Chenyang Zhao, Yinuo Song, and Jingtai Liu%
\thanks{Manuscript created December 2026. This work is supported by the National Natural Science Foundation of China under Grant 62573244. (Corresponding author: Jingtai Liu.)}%
\thanks{The authors are with the Institute of Robotics and Automatic Information System, Nankai University, Tianjin 300350, China; Tianjin Key Laboratory of Intelligent Robotics, Tianjin 300350, China; and also with TBI Center, Nankai University, Tianjin 300350, China (e-mail: caozhenzhong@mail.nankai.edu.cn; liujt@nankai.edu.cn).}%
}

\markboth{Journal of \LaTeX\ Class Files,~Vol.~xx, No.~x, Month~2026}%
{Cao \MakeLowercase{\textit{et al.}}: SurfInst-GS: Surface-Aligned Contrastive Instance Gaussian Splatting SLAM}

\maketitle

\begin{abstract}
Real-time dense simultaneous localization and mapping (SLAM) with open-vocabulary 3D instance understanding and interactive editability remains challenging. Existing open-vocabulary 3D Gaussian Splatting (3DGS) systems either distill high-dimensional language features onto every Gaussian---causing severe memory overhead, cross-boundary feature bleed, and sub-2~FPS mapping---or rely on heavy multimodal large language models (MLLMs) offline. We present \textbf{SurfInst-GS}, a decoupled RGB-D 3DGS SLAM framework uniting surface-aligned instance mapping, lightweight semantic purification, and multi-plane editing. During online mapping at $\sim$30~FPS, SurfInst-GS couples minimum-axis surface flatness regularization with a compact 12-d unit-sphere contrastive instance field and semantic-gradient Gaussian splitting, followed by a 0.33~s closed-form visibility lifting. Offline, in only 4.07~s without any MLLM, it purifies object semantics via Top-3 high-definition SigLIP2 cropping, dual-space Z-score fusion, affinity merging, and 3D connected-component bilateral CRF refinement. Finally, orthogonal 1--3 support-plane decomposition enables 2--3~s interactive multi-plane 3DGS inpainting. On Replica, SurfInst-GS achieves 37.37~dB PSNR, 0.3219 Global-102 mIoU, 55.13\% single-query mAcc (\#1 overall at $\sim$30$\times$ faster mapping), and 96.57\% hole alpha fill. Code is available at \url{https://github.com/zhenzhongcao/SurfInst-GS}.
\end{abstract}


\section{Introduction}
\label{sec:intro}

\IEEEPARstart{E}{mbodied} agents, augmented reality, and digital twins require 3D scene representations that are simultaneously \emph{geometrically accurate}, \emph{photorealistic}, \emph{open-vocabulary queryable at the instance level}, and \emph{physically editable in real time}. While classical dense RGB-D SLAM~\cite{newcombe2011kinectfusion,mccormac2017semanticfusion,mccormac2018fusionpp} and neural implicit SLAM~\cite{zhu2022niceslam,johari2023eslam,wang2023coslam,sandstrom2023pointslam} reconstruct smooth geometry, implicit fields suffer from slow ray marching and poor local editability. Explicit 3D Gaussian Splatting (3DGS)~\cite{kerbl20233dgs} has enabled real-time photorealistic SLAM~\cite{keetha2024splatam,matsuki2024monogs,yan2024gsslam,huang2024photoslam,ha2024gsicpslam}, especially when coupled with fast G-ICP tracking~\cite{ha2024gsicpslam,koide2021fastgicp}.

\begin{figure}[t]
    \centering
    \includegraphics[width=\columnwidth]{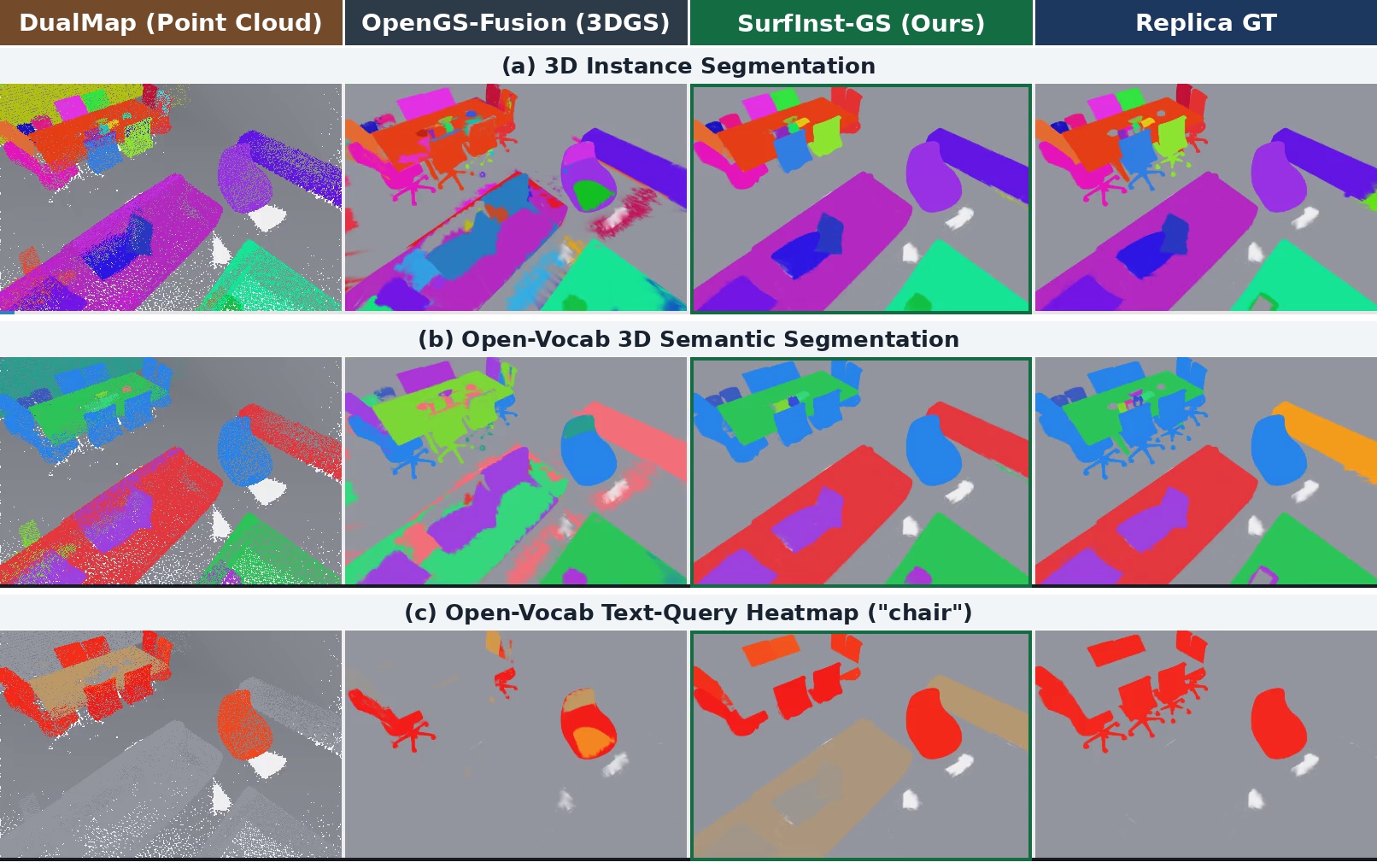}
    \caption{\textbf{Qualitative comparison on Replica \texttt{office3}} across (a) 3D instance segmentation, (b) open-vocabulary 3D semantic segmentation, and (c) open-vocabulary text-query heatmap (``chair''). Compared with point-cloud mapping (DualMap~\cite{jiang2025dualmap}), SurfInst-GS produces dense, hole-free photorealistic surfaces with sharper instance boundaries and higher open-vocabulary recall. Compared with 3DGS mapping (OpenGS-Fusion~\cite{yang2025opengsfusion}), SurfInst-GS eliminates cross-boundary semantic bleed and fragmentation via surface-aligned contrastive separation and 4.07~s MLLM-free purification while running $\sim$30$\times$ faster online.}
    \label{fig:teaser}
\end{figure}

However, endowing real-time 3DGS SLAM with crisp open-vocabulary instance understanding and seamless physical editability faces three core bottlenecks:
\begin{enumerate}
    \item \textbf{High-Dimensional Semantic-Primitive Coupling.} Distilling 512-d CLIP~\cite{radford2021clip} descriptors onto every Gaussian or TSDF voxel~\cite{qin2024langsplat,zhou2024feature3dgs,shi2024legaussians,wu2024opengaussian,yang2025opengsfusion} incurs heavy memory overhead ($\sim$1~FPS in OpenGS-Fusion~\cite{yang2025opengsfusion}) and \emph{cross-boundary gradient conflict}: elongated splats straddling adjacent objects degrade depth accuracy and blur instance edges.
    \item \textbf{Heavy MLLM Post-Processing vs. Point-Cloud Sparsity.} Point-cloud mappers~\cite{gu2024conceptgraphs,werby2024hovsg,jiang2025dualmap} keep object features compact but remain sparse and non-photorealistic, whereas OpenGS-Fusion~\cite{yang2025opengsfusion} relies on a slow, closed-source per-class multimodal LLM (AT-MLLM) to threshold noisy 3D similarity maps.
    \item \textbf{Single-Plane Assumption in 3DGS Editing.} Existing 3DGS editors~\cite{chen2024gaussianeditor,ye2024gaussiangrouping,liu2024infusion,wu2025aurafusion360} either require minutes of diffusion optimization or assume a single flat support plane, leaving dark wall-floor corner cavities and floating supported items when removing corner furniture.
\end{enumerate}

We revisit open-vocabulary 3DGS SLAM from a \emph{decoupled, surface-aligned} perspective and introduce \textbf{SurfInst-GS}. Our key insight is to strictly separate \emph{online geometry-aligned instance carving} from \emph{object-level open-vocabulary recognition}: during $\sim$30~FPS mapping, a compact 12-d unit-sphere contrastive field ($\mathbb{S}^{11}$) coupled with surface flatness regularization and semantic-gradient splitting carves crisp boundaries without lifting 512-d vectors per Gaussian. Afterward, object semantics and topology are purified in merely 4.07~s via visibility-ranked HD cropping and bilateral CRF without any MLLM, while surface-aligned Gaussians naturally enable 2--3~s orthogonal 1--3 plane interactive 3DGS editing.

Our main contributions are:
\begin{itemize}
    \item \textbf{Surface-Aligned Contrastive 3DGS Mapping ($\sim$30~FPS):} Couples 2DGS-inspired flatness regularization with a $1/4$-resolution 12-d unit-sphere contrastive field, \emph{semantic-gradient native splitting}, and a 0.33~s \emph{exact sensor-depth visibility lifting}.
    \item \textbf{4-Second MLLM-Free Purification:} Combines visibility-ranked Top-3 HD SigLIP2 lifting with dual-space Z-score fusion, structural background demotion, single-formula affinity merging, and 3D connected-component + color-normal bilateral CRF refinement.
    \item \textbf{Orthogonal Multi-Plane 3DGS Editing ($\sim$2--3~s):} Extends arbitrary single-plane inpainting to 1--3 orthogonal support planes via sequential RANSAC, half-space seam clipping with corner-splat protection, 5-view LaMa-guided 3DGS refinement, and physical support-graph co-editing.
    \item \textbf{SOTA Performance \& Open-Source System:} On Replica, SurfInst-GS achieves 37.37~dB PSNR, 3.81~cm Depth L1, 0.3219 Global-102 mIoU (+6.81~pt over DualMap), 55.13\% single-query mAcc (\#1 overall at $\sim$30$\times$ faster speed), and 96.57\% hole alpha fill.
\end{itemize}

\section{Related Work}
\label{sec:related}

\subsection{Dense Neural and 3D Gaussian Splatting SLAM}
Classical TSDF/surfel RGB-D SLAM~\cite{newcombe2011kinectfusion,mccormac2017semanticfusion,mccormac2018fusionpp} and neural implicit SLAM~\cite{zhu2022niceslam,johari2023eslam,wang2023coslam,sandstrom2023pointslam} trade off memory, rendering speed, and local editability. Explicit 3DGS~\cite{kerbl20233dgs} has powered real-time SLAM systems such as SplaTAM~\cite{keetha2024splatam}, MonoGS~\cite{matsuki2024monogs}, GS-SLAM~\cite{yan2024gsslam}, Photo-SLAM~\cite{huang2024photoslam}, and 30~FPS G-ICP-based GS-ICP-SLAM~\cite{segal2009gicp,koide2021fastgicp,ha2024gsicpslam}. Semantic 3DGS SLAM extensions (SGS-SLAM~\cite{li2024sgsslam}, SemGauss-SLAM~\cite{zhu2024semgaussslam}, NEDS-SLAM~\cite{ji2024nedsslam}) remain closed-set, run at 0.4--2~FPS, and lack open-vocabulary querying or editing. Inspired by offline planar surfel flattening in 2DGS~\cite{huang20242dgs}, SurfInst-GS integrates flatness regularization and a 12-d contrastive field directly into 30~FPS asynchronous G-ICP 3DGS SLAM.

\subsection{Open-Vocabulary 3D Scene Understanding}
Built on 2D foundation models~\cite{radford2021clip,zhai2023siglip,tschannen2025siglip2,vasu2024mobileclip,kirillov2023sam,zhao2023fastsam,zhang2023mobilesam,cheng2024yoloworld}, point-cloud and scene-graph mappers---OpenScene~\cite{peng2023openscene}, ConceptFusion~\cite{jatavallabhula2023conceptfusion}, ConceptGraphs~\cite{gu2024conceptgraphs}, HOV-SG~\cite{werby2024hovsg}, and online DualMap~\cite{jiang2025dualmap}---achieve compact object memory but lack dense photorealism and hole inpainting. Conversely, language-embedded 3DGS methods~\cite{kerr2023lerf,qin2024langsplat,zhou2024feature3dgs,shi2024legaussians,zuo2024fmgs,wu2024opengaussian} and SAM-lifting clusterers~\cite{ye2024gaussiangrouping,cen2025saga,choi2024clickgaussian,silva2024cgc} are predominantly offline. Online OpenGS-Fusion~\cite{yang2025opengsfusion} runs at $\sim$1.02~FPS and requires a heavy per-class MLLM (AT-MLLM). \emph{In contrast}, SurfInst-GS decouples 30~FPS 12-d contrastive separation from 4.07~s HD SigLIP2 + dual-space Z-score + bilateral CRF~\cite{krahenbuhl2011densecrf} purification, surpassing OpenGS-Fusion in mAcc (+5.94~pt) without any MLLM at $\sim$30$\times$ speed.

\subsection{3D Gaussian Splatting Scene Editing and Inpainting}
Radiance-field and 3DGS inpainting methods---including SPIn-NeRF~\cite{mirzaei2023spinnerf}, Instruct-NeRF2NeRF~\cite{haque2023in2n}, GaussianEditor~\cite{chen2024gaussianeditor}, Gaussian Grouping~\cite{ye2024gaussiangrouping}, InFusion~\cite{liu2024infusion}, and AuraFusion360~\cite{wu2025aurafusion360}---rely on 2D LaMa~\cite{suvorov2022lama} or multi-minute diffusion priors, while fast heuristic patchers assume a single flat support plane and ignore physical support relations. \emph{In contrast}, SurfInst-GS leverages surface-aligned Gaussians for 1--3 orthogonal support-plane decomposition with half-space seam clipping and support-graph co-editing in 2--3~s.

\section{Methodology}
\label{sec:method}

\subsection{System Overview and Representation}
\label{sec:overview}

\begin{figure*}[t]
    \centering
    \includegraphics[width=\textwidth]{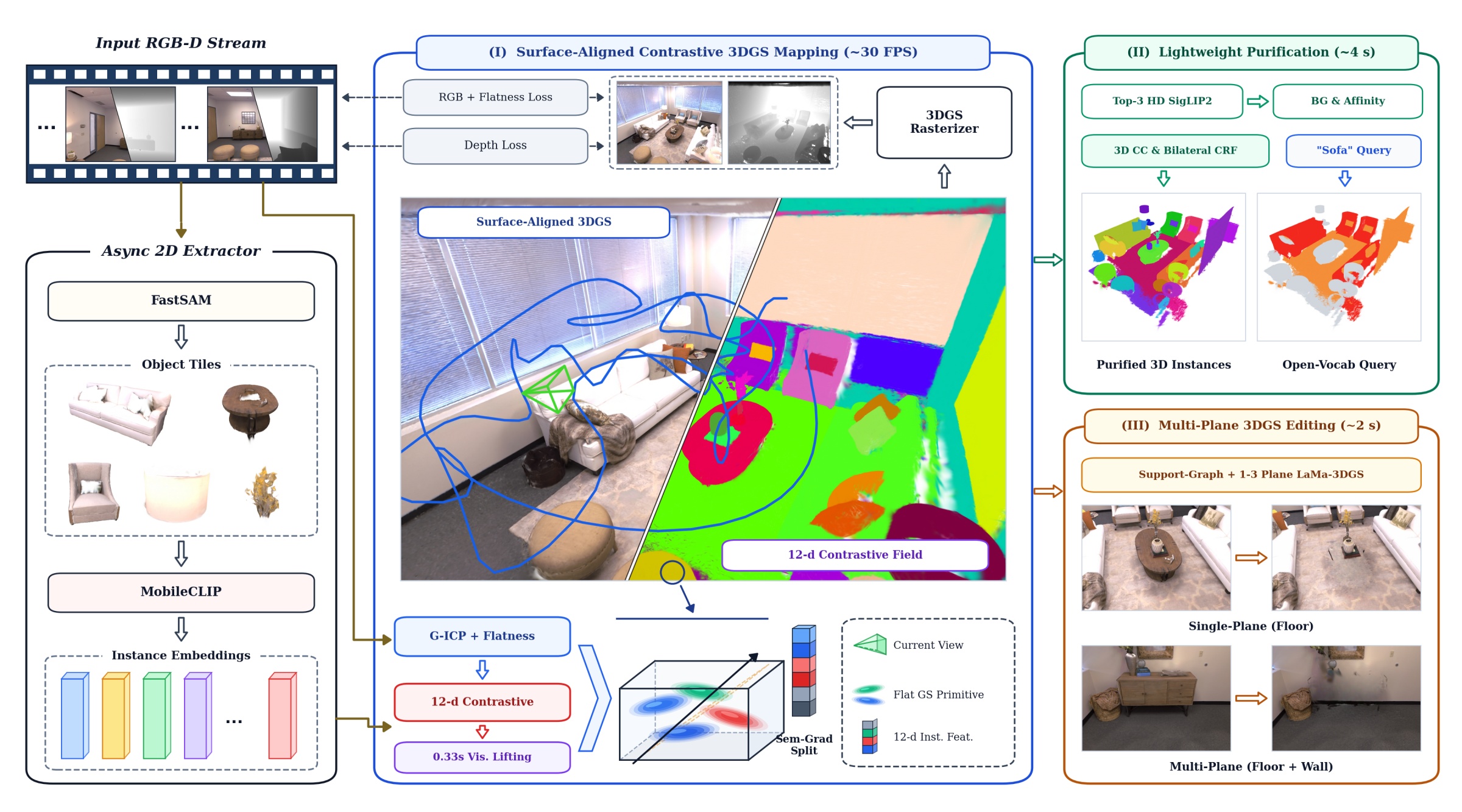}
    \caption{\textbf{Complete system architecture of SurfInst-GS.} (Left) An incoming 30~FPS RGB-D stream drives real-time G-ICP tracking while an asynchronous keyframe worker extracts 2D instance tiles (FastSAM) and embeddings (MobileCLIP) over non-blocking TCP IPC. \textbf{(I)} Online \emph{Surface-Aligned Contrastive 3DGS Mapping} jointly optimizes photorealistic 3DGS, minimum-axis surface flatness ($\mathcal{L}_{\mathrm{flat}}$), and a 12-d unit-sphere contrastive field ($\mathcal{L}_{\mathrm{ProtoNCE}}$) with semantic-gradient native splitting and 0.33~s exact sensor-depth visibility lifting. \textbf{(II)} 4~s \emph{Lightweight Purification} performs Top-3 HD SigLIP2 lifting, structural background demotion, single-formula affinity merging, and 3D CC + bilateral CRF cleanup. \textbf{(III)} 2--3~s \emph{Multi-Plane 3DGS Editing} executes support-graph co-editing and 1--3 orthogonal support-plane LaMa-guided native 3DGS hole refinement.}
    \label{fig:architecture}
\end{figure*}

As illustrated in Fig.~\ref{fig:architecture}, \textbf{SurfInst-GS} takes a live stream of RGB-D frames $\{(\mathbf{I}_t, \mathbf{D}_t)\}_{t=1}^T$ and maintains an explicit set of surface-aligned 3D Gaussians $\mathcal{G} = \{g_i\}_{i=1}^N$. Each Gaussian primitive $g_i$ is parameterized by its 3D mean $\boldsymbol{\mu}_i \in \mathbb{R}^3$, anisotropic log-scale $\mathbf{s}_i = (s_{i,1}, s_{i,2}, s_{i,3})^\top \in \mathbb{R}_+^3$, orientation quaternion $\mathbf{q}_i \in \mathbb{H}$ (yielding rotation matrix $\mathbf{R}_i \in SO(3)$ and covariance $\boldsymbol{\Sigma}_i = \mathbf{R}_i \operatorname{diag}(\mathbf{s}_i^2) \mathbf{R}_i^\top$), opacity $\alpha_i \in (0,1)$, spherical harmonics color $\mathbf{c}_i$, a compact \textbf{12-dimensional unit-sphere instance embedding} $\mathbf{f}_i \in \mathbb{R}^{12}$ (normalized to $\hat{\mathbf{f}}_i = \mathbf{f}_i / \|\mathbf{f}_i\|_2 \in \mathbb{S}^{11}$), and a discrete instance identifier $y_i \in \{0, 1, \dots, K\}$ where $y_i = 0$ denotes structural background.

To sustain $\sim$30~FPS throughput without blocking camera tracking, SurfInst-GS decouples online execution into three asynchronous processes:
\begin{enumerate}
    \item \textbf{G-ICP Tracking Process:} Estimates 6-DoF camera poses $\mathbf{T}_t \in SE(3)$ at $\sim$30~FPS using voxelized G-ICP~\cite{koide2021fastgicp,ha2024gsicpslam} directly against the shared Gaussian covariances.
    \item \textbf{Asynchronous Keyframe Semantic Worker:} Subsamples keyframes at stride $\Delta_{\mathrm{kf}} = 10$ ($\sim$190 keyframes per 2,000-frame Replica sequence) and runs FastSAM~\cite{zhao2023fastsam} (with MobileSAM refinement) + YOLO-World~\cite{cheng2024yoloworld} + MobileCLIP-S2~\cite{vasu2024mobileclip} in a separate process over non-blocking TCP IPC, returning globally tracked 2D instance masks $\mathbf{M}_t \in \mathbb{Z}_{\ge 0}^{H \times W}$, ID remap tables $\mathcal{R}_t$, and object-level 512-d online embeddings $\{\mathbf{e}_k^{\mathrm{mob}}\}$.
    \item \textbf{Differentiable 3DGS Mapping Process:} Optimizes photometric, geometric, flatness, and 12-d contrastive objectives concurrently. Upon stream completion, a 4~s lightweight purification module refines 3D topology and open-vocabulary semantics (Stage~II), enabling 2--3~s interactive single- and multi-plane 3DGS editing (Stage~III).
\end{enumerate}

\subsection{Stage I: Surface-Aligned Contrastive 3DGS Mapping}
\label{sec:stage1}

\subsubsection{Surface-Aligned Flatness Regularization}
\begin{figure}[!t]
    \centering
    \includegraphics[width=\columnwidth]{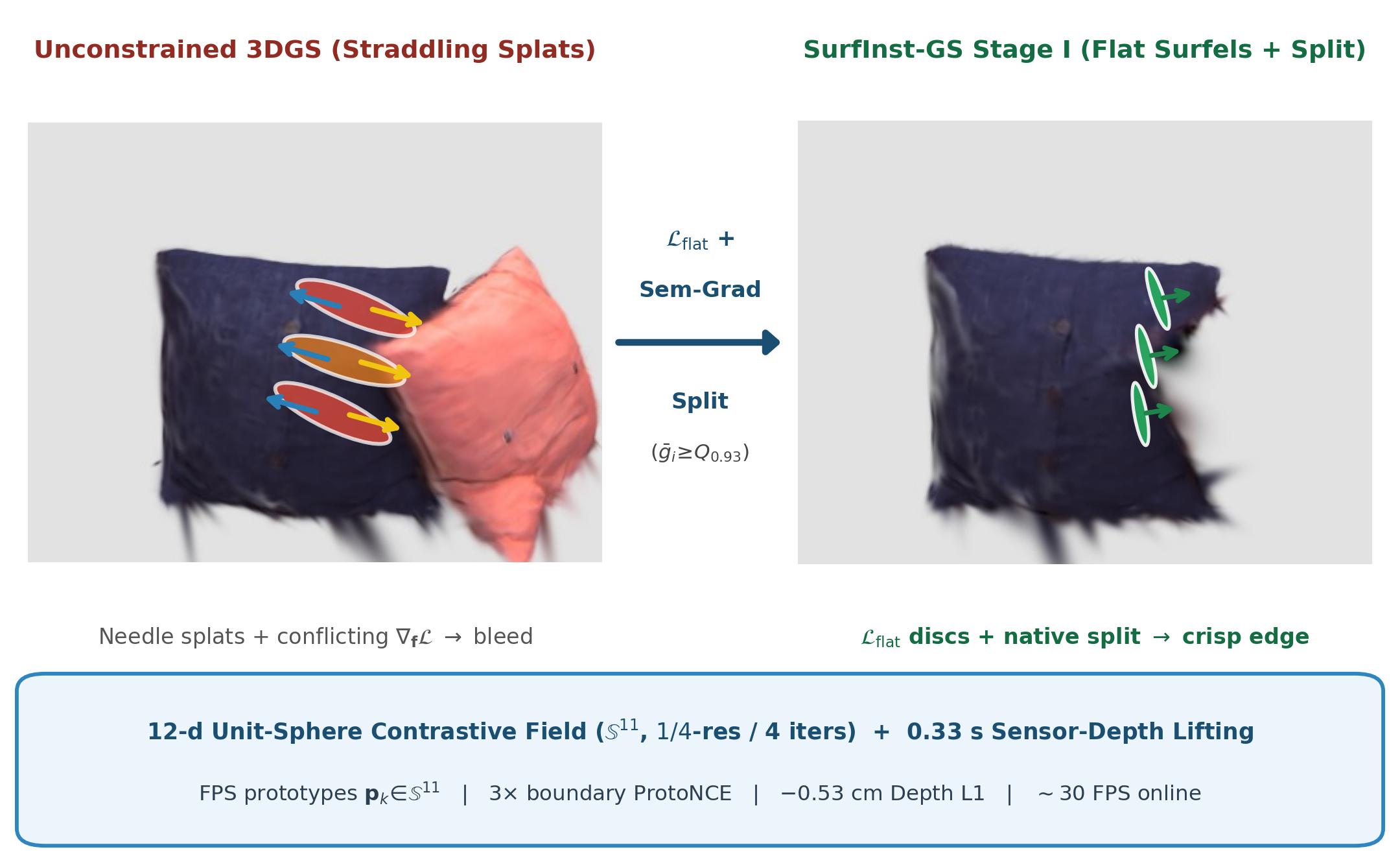}
    \caption{\textbf{Stage-I geometric-semantic coupling on a real 3DGS cushion (\texttt{office3}).} Unconstrained 3DGS produces elongated splats straddling the blue--pink cushion seam under opposing semantic gradients $\nabla_{\mathbf{f}}\mathcal{L}$. Minimum-axis flatness ($\mathcal{L}_{\mathrm{flat}}$) and semantic-gradient native splitting ($\bar{g}_i \ge Q_{0.93}$) collapse and split boundary splats into surface-aligned surfel discs separated on $\mathbb{S}^{11}$.}
    \label{fig:method_s1}
\end{figure}

As illustrated in Fig.~\ref{fig:method_s1}, standard 3DGS SLAM frequently produces elongated ``needle-like'' floating splats that inflate photometric PSNR slightly while corrupting object boundaries and surface normals. Inspired by 2DGS~\cite{huang20242dgs}, we enforce that every Gaussian collapses along its shortest principal axis onto the underlying physical surface via a lightweight minimum-axis flatness penalty:
\begin{equation}
    \mathcal{L}_{\mathrm{flat}} = \frac{\lambda_{\mathrm{flat}}}{N} \sum_{i=1}^{N} \max\!\Big(0,\, \min_{d \in \{1,2,3\}} s_{i,d} - s_{\min}\Big),
    \label{eq:flatness}
\end{equation}
where $\lambda_{\mathrm{flat}} = 0.4$ and $s_{\min} = 2\,\text{mm}$ prevents numerical degeneracy while allowing thin surfel discs. Combined with anisotropy regularization $\mathcal{L}_{\mathrm{aniso}}$ and periodic floater pruning (every 200 iterations, removing splats with $\alpha_i < 0.015$, $\max(\mathbf{s}_i) > 0.14\,\text{m}$, or aspect ratio $>12$), Eq.~\eqref{eq:flatness} aligns the shortest-axis normal $\mathbf{n}_i = \mathbf{R}_i \mathbf{e}_{d^*}$ ($d^* = \arg\min_d s_{i,d}$) accurately with real scene surfaces.

\subsubsection{12-d Unit-Sphere Contrastive Prototype Bank}
Rather than distilling 512-d language vectors onto every Gaussian, we maintain a dynamic bank of quasi-orthogonal unit prototypes $\mathcal{P} = \{\mathbf{p}_k \in \mathbb{S}^{11}\}_{k \in \mathcal{K}}$ on the 12-d hypersphere (with $\mathbf{p}_0 = [1, 0, \dots, 0]^\top$ reserved for background). Whenever a new instance ID $k$ arrives from the asynchronous semantic worker, its prototype $\mathbf{p}_k$ is initialized via farthest-point sampling from $M = 48$ random unit candidates to maximize angular separation:
\begin{equation}
    \mathbf{p}_k = \arg\min_{\mathbf{u} \in \mathcal{U}_{48} \subset \mathbb{S}^{11}} \max_{j \in \mathcal{K}} \left| \mathbf{u}^\top \mathbf{p}_j \right|.
    \label{eq:fps_proto}
\end{equation}
When the semantic worker merges two tracked instances ($k_{\mathrm{old}} \to k_{\mathrm{new}}$), the prototype bank applies path-compressed remapping in $O(1)$ without re-initializing Gaussians.

To keep rendering overhead negligible ($<$1.5~ms), we rasterize the normalized 12-d embeddings $\hat{\mathbf{f}}_i \in \mathbb{S}^{11}$ at \emph{quarter resolution} ($H/4 \times W/4$, i.e., $1/16$ pixel count) every fourth mapping iteration by chunking the 12 channels into four 3-channel passes through the native CUDA 3DGS rasterizer:
\begin{equation}
    \mathbf{F}(\mathbf{u}) = \sum_{i \in \mathcal{N}(\mathbf{u})} \hat{\mathbf{f}}_i \, \alpha_i \prod_{j=1}^{i-1} (1 - \alpha_j) \in \mathbb{R}^{12},
    \label{eq:feat_render}
\end{equation}
preserving exact analytical gradients w.r.t. $\mathbf{f}_i, \boldsymbol{\mu}_i, \mathbf{s}_i, \mathbf{q}_i$, and $\alpha_i$.

Given the downsampled keyframe instance mask $\mathbf{M}_t$ and valid depth mask $\Omega_t$, we detect 1-pixel dilated 4-neighbor instance boundary pixels $\mathcal{B}_t \subset \Omega_t$ and assign pixel weights $w(\mathbf{u}) = 3.0$ if $\mathbf{u} \in \mathcal{B}_t$ else $1.0$. We optimize a joint \emph{dense prototype alignment} + \emph{boundary-focused ProtoNCE}~\cite{li2021pcl} objective:
\begin{equation}
\begin{aligned}
    \mathcal{L}_{\mathrm{align}} = \frac{1}{\sum_{\mathbf{u} \in \Omega_t} w(\mathbf{u})} \sum_{\mathbf{u} \in \Omega_t} w(\mathbf{u}) \Big( & \|\mathbf{F}(\mathbf{u}) - \mathbf{p}_{m(\mathbf{u})}\|_1 \\
    & + \tfrac{1}{2}\big(1 - \hat{\mathbf{F}}(\mathbf{u})^\top \mathbf{p}_{m(\mathbf{u})}\big) \Big),
\end{aligned}
    \label{eq:l_align}
\end{equation}
\begin{equation}
    \mathcal{L}_{\mathrm{ProtoNCE}} = -\frac{1}{|\mathcal{S}_t|} \sum_{\mathbf{u} \in \mathcal{S}_t} \log \frac{\exp\!\big(\hat{\mathbf{F}}(\mathbf{u})^\top \mathbf{p}_{m(\mathbf{u})} / \tau\big)}{\sum_{k \in \mathcal{K}_t} \exp\!\big(\hat{\mathbf{F}}(\mathbf{u})^\top \mathbf{p}_k / \tau\big)},
    \label{eq:l_protonce}
\end{equation}
where $m(\mathbf{u}) = \mathbf{M}_t(\mathbf{u})$, $\hat{\mathbf{F}}(\mathbf{u}) = \mathbf{F}(\mathbf{u}) / \|\mathbf{F}(\mathbf{u})\|_2$, $\mathcal{S}_t \subseteq \mathcal{B}_t$ randomly samples up to $N_b = 1024$ boundary pixels, $\mathcal{K}_t$ is the set of active prototypes in keyframe $t$, and $\tau = 0.12$. The total online mapping loss is:
\begin{equation}
\begin{aligned}
    \mathcal{L}_{\mathrm{total}} =\;& \mathcal{L}_{\mathrm{rgb}} + 0.1 \mathcal{L}_{\mathrm{depth}} + \mathcal{L}_{\mathrm{aniso}} + \mathcal{L}_{\mathrm{flat}} \\
    & + 0.15\big(\mathcal{L}_{\mathrm{align}} + 0.15 \mathcal{L}_{\mathrm{ProtoNCE}}\big),
\end{aligned}
    \label{eq:l_total}
\end{equation}
where $\mathcal{L}_{\mathrm{rgb}} = (1 - \lambda_{\mathrm{ssim}})\mathcal{L}_1 + \lambda_{\mathrm{ssim}}(1 - \mathrm{SSIM})$ and $\mathcal{L}_{\mathrm{depth}}$ is normalized L1 depth error.

\subsubsection{Semantic-Gradient Native Boundary Splitting}
A critical phenomenon we uncover in our ablations (Section~\ref{sec:ablation}) is that adding $\mathcal{L}_{\mathrm{align}} + \mathcal{L}_{\mathrm{ProtoNCE}}$ without adapting primitive topology causes \emph{cross-boundary gradient conflict}: a single Gaussian straddling two neighboring objects (e.g., a cushion against a sofa) receives opposing gradient pulls in $\mathbb{S}^{11}$, degrading depth L1 error from 7.66~cm to 8.21~cm. To resolve this conflict natively within 3DGS, we accumulate each Gaussian's instance-embedding gradient norm across iterations:
\begin{equation}
    \bar{g}_i = \frac{1}{h_i} \sum_{t: \|\nabla_{\mathbf{f}_i}\mathcal{L}_t\|_2 > 10^{-7}} \left\| \frac{\partial \mathcal{L}_{\mathrm{total}}}{\partial \mathbf{f}_i} \right\|_2,
    \label{eq:sem_grad}
\end{equation}
where $h_i$ counts non-zero gradient hits. Every 600 iterations, Gaussians satisfying $h_i \ge 3$, $\max(\mathbf{s}_i) \ge 1.2\,\text{cm}$, and $\bar{g}_i \ge Q_{0.93}(\bar{\mathbf{g}})$ (capped at 20,000 per pass) are split into two child primitives along their principal axis $\mathbf{u}_{\max} = \mathbf{R}_i \mathbf{e}_{\arg\max \mathbf{s}_i}$:
\begin{equation}
    \boldsymbol{\mu}_i^{\pm} = \boldsymbol{\mu}_i \pm 0.45\, s_{i,\max}\mathbf{u}_{\max},\quad
    \mathbf{s}_i^{\pm} = \frac{\mathbf{s}_i}{1.6},\quad
    \mathbf{f}_i^{\pm} = \mathbf{f}_i \pm \boldsymbol{\epsilon},
    \label{eq:sem_split}
\end{equation}
with tiny opposing symmetry-breaking perturbation $\boldsymbol{\epsilon} \sim \mathcal{N}(\mathbf{0}, 0.02^2 \mathbf{I})$. Both children rapidly specialize onto opposing sides of the object boundary, eliminating gradient conflict and tightening splat scale.

\subsubsection{Exact Closed-Form Sensor-Depth Visibility Lifting}
While $\hat{\mathbf{f}}_i$ cleanly separates boundaries during optimization, linear superposition of prototypes in 12-d space can occasionally yield spurious nearest-neighbor collisions for occluded or translucent surfaces (e.g., rugs). At the end of Stage~I, we perform a single-pass exact visibility-weighted posterior accumulation over all $K$ finalized instances across all keyframes $\mathcal{T}_{\mathrm{kf}}$ in $\sim$0.33~s (using an $N \times K$ \texttt{float16} accumulator):
\begin{equation}
\begin{aligned}
    P_{\mathrm{vis}}(i, k) = \sum_{t \in \mathcal{T}_{\mathrm{kf}}} & \mathbb{I}\!\big(|z_{i,t} - \mathbf{D}_t(\mathbf{u}_{i,t})| \le \delta_d\big) \\
    & \cdot \mathbb{I}\!\big(\mathbf{M}_t(\mathbf{u}_{i,t}) = k\big) \cdot \omega_{i,t},
\end{aligned}
    \label{eq:vis_post}
\end{equation}
where $\delta_d = 4.5\,\text{cm}$ uses exact sensor depth $\mathbf{D}_t$, and the visibility confidence weight $\omega_{i,t} = w_{\mathrm{bg}}(k) \cdot \max(|\mathbf{n}_i^\top \mathbf{v}_{i,t}|, 0.15) \cdot \gamma_{\mathrm{edge}}(\mathbf{u}_{i,t})$ down-weights background votes ($w_{\mathrm{bg}}(0)=0.35$, $w_{\mathrm{bg}}(k>0)=1.0$), grazing viewing angles, and depth-discontinuity rims ($\gamma_{\mathrm{edge}}=0.15$ where local $3\times 3$ depth range exceeds 5~cm). Normalizing $P_{\mathrm{vis}}$ and fusing it with the online differentiable contrastive posterior yields the Stage-I instance assignment:
\begin{equation}
    y_i^{(1)} = \arg\max_{k \in \{0,\dots,K\}} \left[ \tilde{P}_{\mathrm{vis}}(i, k) + \beta \, \operatorname{softmax}_k\!\left(\frac{\hat{\mathbf{f}}_i^\top \mathbf{p}_k}{\tau}\right) \right],
    \label{eq:fused_lift}
\end{equation}
with $\beta = 0.25$. Algorithm~\ref{alg:stage1} summarizes Stage~I.

\begin{algorithm}[t]
\caption{Stage I: Online Surface-Aligned Contrastive 3DGS Mapping}
\label{alg:stage1}
\begin{algorithmic}[1]
\Require RGB-D stream $\{(\mathbf{I}_t, \mathbf{D}_t)\}_{t=1}^T$, async SemanticWorker
\Ensure Surface-aligned 3DGS $\mathcal{G}$, Stage-I labels $\{y_i^{(1)}\}$, online embeddings $\{\mathbf{e}_k^{\mathrm{mob}}\}$
\State Initialize prototype bank $\mathcal{P} \leftarrow \{0 \mapsto \mathbf{p}_0\}$, map $\mathcal{G} \leftarrow \emptyset$
\For{each incoming frame $t = 1 \dots T$}
    \State Estimate pose $\mathbf{T}_t \leftarrow \text{FastGICP}(\mathbf{D}_t, \mathcal{G})$ \Comment{$\sim$30 FPS}
    \If{$t \bmod \Delta_{\mathrm{kf}} = 0$}
        \State Send $(\mathbf{I}_t, \mathbf{D}_t, \mathbf{T}_t)$ asynchronously to SemanticWorker
    \EndIf
    \State Poll non-blocking results $(\mathbf{M}_\tau, \mathcal{R}_\tau)$; apply $\mathcal{R}_\tau$ to $\mathcal{P}$ and register new IDs via Eq.~\eqref{eq:fps_proto}
    \State Optimize $\mathcal{G}$ with $\mathcal{L}_{\mathrm{rgb}} + 0.1\mathcal{L}_{\mathrm{depth}} + \mathcal{L}_{\mathrm{aniso}} + \mathcal{L}_{\mathrm{flat}}$ (Eq.~\eqref{eq:flatness})
    \If{$\text{iter} \bmod 4 = 0$ and $|\mathcal{M}_{\mathrm{kf}}| > 0$}
        \State Render $1/4$-res 12-d field $\mathbf{F}$ (Eq.~\eqref{eq:feat_render}); add $0.15(\mathcal{L}_{\mathrm{align}} + 0.15\mathcal{L}_{\mathrm{ProtoNCE}})$ (Eqs.~\eqref{eq:l_align}--\eqref{eq:l_protonce})
        \State Accumulate $\|\nabla_{\mathbf{f}_i}\mathcal{L}\|_2$ via Eq.~\eqref{eq:sem_grad}
    \EndIf
    \If{$\text{iter} \bmod 600 = 0$}
        \State Execute semantic-gradient native splitting via Eq.~\eqref{eq:sem_split}
    \EndIf
\EndFor
\State Drain SemanticWorker; compute $y_i^{(1)}$ via exact visibility posterior fusion (Eqs.~\eqref{eq:vis_post}--\eqref{eq:fused_lift}) in 0.33~s
\end{algorithmic}
\end{algorithm}

\subsection{Stage II: Lightweight Semantic \& Topological Purification}
\label{sec:stage2}

\begin{figure}[t]
    \centering
    \includegraphics[width=\columnwidth]{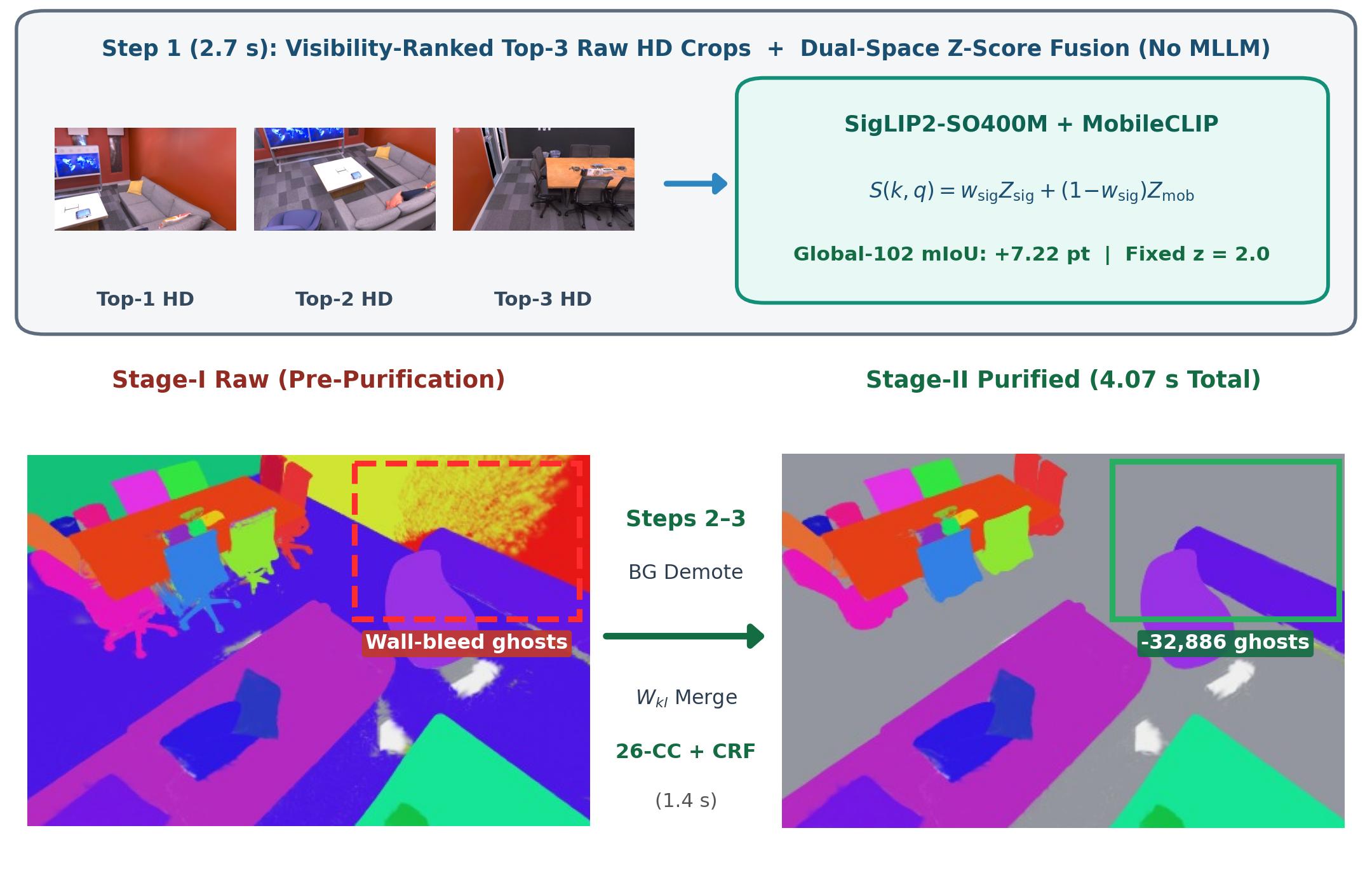}
    \caption{\textbf{Stage-II 4-second lightweight purification illustrated on \texttt{office3}.} \textbf{Top:} Visibility-ranked Top-3 raw HD keyframe crops are lifted via SigLIP2-SO400M and fused with MobileCLIP using dual-space Z-scores ($z=2.0$, no MLLM). \textbf{Bottom:} Structural background demotion, affinity merging ($W_{kl}$), 26-connected 4~cm ghost pruning ($-$32,886 wall-bleed splats), and bilateral CRF cleanly remove floating wall artifacts in 1.4~s.}
    \label{fig:method_s2}
\end{figure}
Online keyframe segmentation inevitably suffers from three artifacts: (i) low-resolution / partially occluded online CLIP features, (ii) large planar walls or floors occasionally leaked as foreground instances, and (iii) over-segmented object fragments and sparse wall-bleed ghost splats. Instead of invoking slow MLLMs, SurfInst-GS resolves all three in $\sim$4.07~s via three lightweight geometric-semantic passes (Fig.~\ref{fig:method_s2}, Algorithm~\ref{alg:stage2}).

\subsubsection{Step 1: Visibility-Ranked Top-3 HD SigLIP2 Lifting \& Dual-Space Fusion}
For each 3D instance $k \in \{1, \dots, K\}$, we project its 3D Gaussians into all saved keyframe poses $\mathbf{T}_t$ and score each view $t$ by visible unoccluded splat count and bounding-box interiority. We select the \textbf{Top-3 highest-visibility original HD RGB keyframes}, crop tight padded regions (15\% context margin) directly from the raw sensor frames---avoiding 3DGS rendering blur---and run a single batched forward pass through \texttt{SigLIP2-SO400M}~\cite{tschannen2025siglip2} to obtain a normalized 1152-d object embedding $\mathbf{g}_k^{\mathrm{sig}}$. At query time, given text prompt set $\mathcal{Q}$, we fuse offline SigLIP2 and online MobileCLIP similarities via \emph{Dual-Space Z-Score Standardization}:
\begin{equation}
\begin{aligned}
    S(k, q) =\;& w_{\mathrm{sig}} \frac{s_{\mathrm{sig}}(k, q) - \mu_{\mathrm{sig}}(k)}{\sigma_{\mathrm{sig}}(k)} \\
    & + (1 - w_{\mathrm{sig}}) \frac{s_{\mathrm{mob}}(k, q) - \mu_{\mathrm{mob}}(k)}{\sigma_{\mathrm{mob}}(k)},
\end{aligned}
    \label{eq:dualspace}
\end{equation}
where $s_{\cdot}(k,q) = \cos(\mathbf{e}_k^{\cdot}, \mathbf{t}_q^{\cdot})$ and $(\mu_{\cdot}(k), \sigma_{\cdot}(k))$ are per-instance mean and standard deviation across candidate classes. Row-wise Z-score normalization removes calibration bias between heterogeneous vision-language models, allowing a single fixed threshold ($z = 2.0$) to outperform per-class MLLM thresholding~\cite{yang2025opengsfusion}.

\subsubsection{Step 2: Structural Background Soft Demotion \& Single-Formula Affinity Merge}
For each instance $k$, we compute PCA eigenvalues $\lambda_0 \le \lambda_1 \le \lambda_2$, planarity $\pi_k = (\lambda_1 - \lambda_0)/\lambda_2$, dominant normal $\mathbf{n}_k$, and spatial span $L_k$. An instance is softly demoted to background ($y \leftarrow 0$) if it satisfies large structural plane geometry ($\pi_k > 0.78, L_k > 1.60\,\text{m}, |k| > 15{,}000$, or horizontal floor/ceiling bounds $|n_{k,z}| > 0.88, L_k > 1.35\,\text{m}$) \emph{and} its maximum SigLIP2 similarity to structural prompts (\emph{wall, floor, ceiling}) exceeds foreground prompts by at least $0.03$.

Next, to consolidate over-segmented fragments without falsely merging distinct adjacent objects (e.g., neighboring window blinds), we evaluate every spatially adjacent foreground pair $(k, l)$ (surface 5th-percentile distance $d_{\mathrm{surf}} \le 0.08\,\text{m}$, excluding pairs of two large objects with $\min(|k|, |l|) > 12{,}000$ and $\min/\max > 0.35$) using a single unified semantic-geometric affinity formula:
\begin{equation}
\begin{aligned}
    W_{kl} =\;& \cos(\mathbf{g}_k^{\mathrm{sig}}, \mathbf{g}_l^{\mathrm{sig}}) \cdot \exp\!\left(-\frac{d_{\mathrm{surf}}^2}{2\sigma_d^2}\right) \\
    & \cdot \exp\!\left(-\frac{\|\bar{\mathbf{c}}_k - \bar{\mathbf{c}}_l\|_2^2}{2\sigma_c^2}\right) \cdot \frac{1 + |\mathbf{n}_k^\top \mathbf{n}_l|}{2},
\end{aligned}
    \label{eq:affinity}
\end{equation}
with $\sigma_d = 0.05\,\text{m}$ and $\sigma_c = 0.18$. Pairs with $W_{kl} \ge 0.72$ are merged via Union-Find.

\subsubsection{Step 3: 3D Connected-Component Ghost Pruning \& Color-Normal Bilateral CRF}
To eliminate wall-bleed ghosts and isolated floating specks, we voxelize each surviving foreground instance at 4~cm resolution and run 26-connected 3D component labeling. Only the largest main component and substantial nearby secondary components ($\ge 20\%$ of main count and $\le 12\,\text{cm}$ surface gap) are retained; all detached ghost fragments are demoted to background. Finally, we execute a single-pass $k$-NN ($k=12$) color-normal bilateral CRF~\cite{krahenbuhl2011densecrf} over all Gaussians:
\begin{equation}
    w_{ij} = \exp\!\left(-\frac{\|\boldsymbol{\mu}_i - \boldsymbol{\mu}_j\|_2^2}{2\sigma_p^2}\right) \exp\!\left(-\frac{\|\mathbf{c}_i - \mathbf{c}_j\|_2^2}{2\sigma_{\mathrm{col}}^2}\right) (\mathbf{n}_i^\top \mathbf{n}_j)^2,
    \label{eq:crf}
\end{equation}
with $\sigma_p = 3\,\text{cm}$ and $\sigma_{\mathrm{col}} = 0.10$. The normal alignment term $(\mathbf{n}_i^\top \mathbf{n}_j)^2$ prevents label bleeding across orthogonal wall-floor or sofa-cushion corners while sharpening fuzzy rims.

\begin{algorithm}[t]
\caption{Stage II: 4-Second Lightweight Purification}
\label{alg:stage2}
\begin{algorithmic}[1]
\Require Stage-I 3DGS $\mathcal{G}$ with $\{y_i^{(1)}\}$, keyframes $\{\mathbf{I}_t, \mathbf{T}_t\}$, online embeddings $\{\mathbf{e}_k^{\mathrm{mob}}\}$
\Ensure Purified instance labels $\{y_i^{(2)}\}$, dual-space features $\{\mathbf{g}_k^{\mathrm{sig}}, \mathbf{e}_k^{\mathrm{mob}}\}$
\State \textbf{Step 1 (Top-3 HD Lifting):} Rank keyframes by visible splat count per instance $k$; crop Top-3 raw HD frames and encode $\{\mathbf{g}_k^{\mathrm{sig}}\}$ via batched SigLIP2-SO400M
\State \textbf{Step 2 (BG Demotion \& Affinity Merge):}
\For{each instance $k$}
    \If{planar structural geometry \textbf{and} $s_{\mathrm{struct}}(k) > s_{\mathrm{fg}}(k) + 0.03$}
        \State Demote $k \to 0$
    \EndIf
\EndFor
\State Merge adjacent foreground pairs with $W_{kl} \ge 0.72$ (Eq.~\eqref{eq:affinity}) via Union-Find
\State \textbf{Step 3 (3D CC \& Bilateral CRF):} Prune detached 4~cm 26-connected ghost components; apply 1-pass bilateral CRF (Eq.~\eqref{eq:crf}) to yield $\{y_i^{(2)}\}$
\end{algorithmic}
\end{algorithm}

\subsection{Stage III: Orthogonal Support-Plane Decomposition \& Multi-Plane 3DGS Editing}
\label{sec:stage3}

\begin{figure}[t]
    \centering
    \includegraphics[width=\columnwidth]{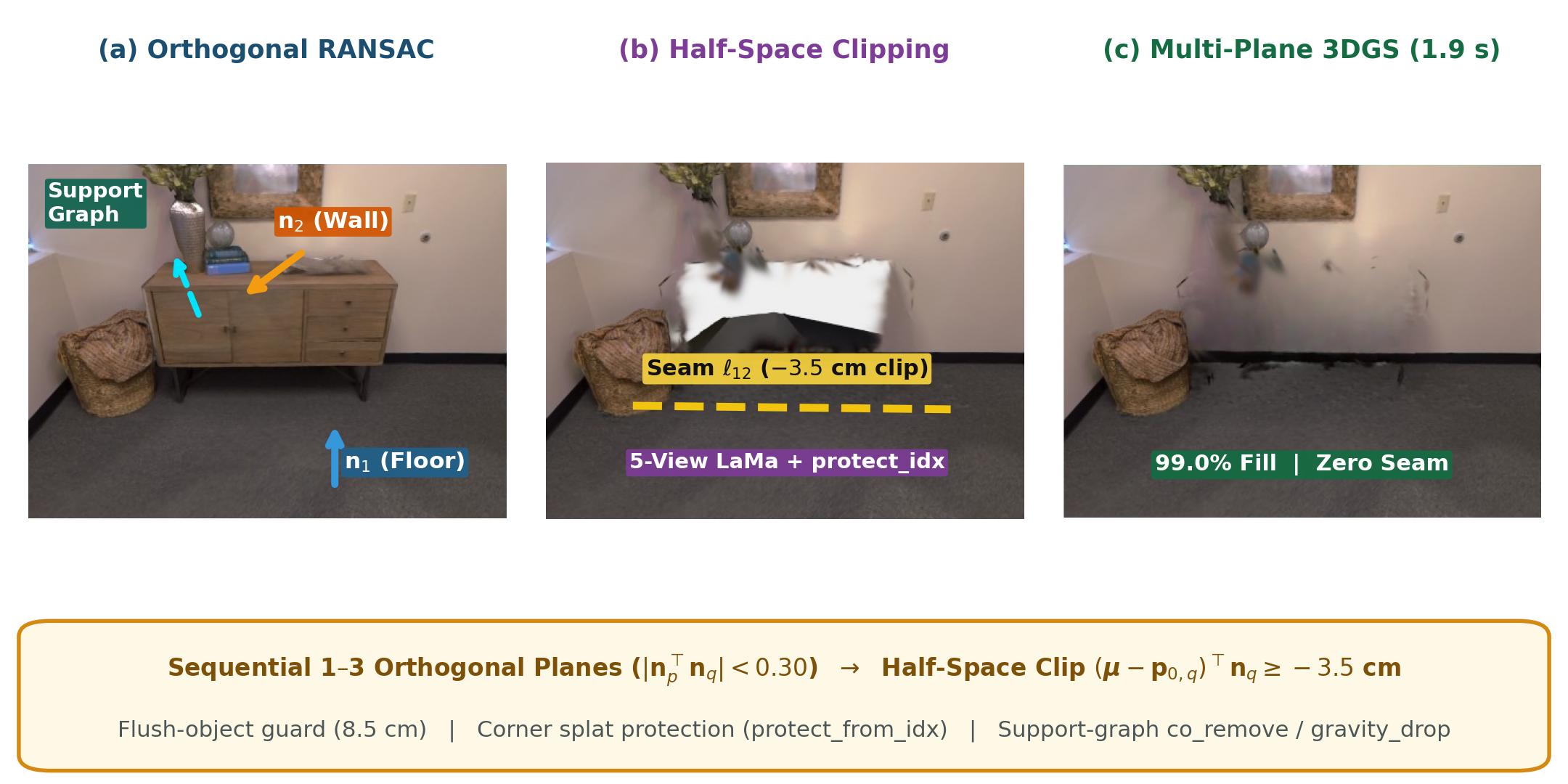}
    \caption{\textbf{Stage-III multi-plane editing illustrated on a real \texttt{room1} cabinet corner.} \textbf{(a)} Orthogonal RANSAC extracts floor ($\mathbf{n}_1$) and wall ($\mathbf{n}_2$) planes while the support graph flags resting items. \textbf{(b)} Half-space seam clipping ($-3.5$~cm along $\ell_{12}$) with \texttt{protect\_from\_idx} guides 5-view LaMa 3DGS refinement. \textbf{(c)} Seamless corner completion in 1.9~s (99.0\% fill, zero dark seam).}
    \label{fig:method_s3}
\end{figure}
Once a target instance $k^*$ is selected (via open-vocabulary text query or 3D click in Viser), SurfInst-GS performs physically consistent removal and hole completion in $\sim$2--3~s (Fig.~\ref{fig:method_s3}, Algorithm~\ref{alg:stage3}).

\subsubsection{Physical Support-Graph Co-Editing}
Before removing $k^*$, we construct a local vertical support graph by checking surrounding instances $j \ne k^*$ whose bottom $z$-percentile lies within $[-0.04, +0.10]\,\text{m}$ of the top surface of $k^*$ with horizontal XY footprint overlap $\ge 35\%$. Dependent objects (e.g., books/vases atop a cabinet or shelf) are automatically handled via either \texttt{co\_remove} (removed jointly with $k^*$) or \texttt{gravity\_drop} (rigidly translated downward onto the supporting floor plane).

\subsubsection{Sequential 1--3 Orthogonal Support-Plane Decomposition}
Unlike prior single-plane patchers, we sample a surrounding 3D shell around the removed object's bounding box and run sequential RANSAC to extract up to $P \in \{1, 2, 3\}$ nearly orthogonal support planes $\{(\mathbf{n}_p, \mathbf{p}_{0,p})\}_{p=1}^P$ satisfying $|\mathbf{n}_p^\top \mathbf{n}_q| < 0.30$ for $p \ne q$ (covering floors, vertical walls, ceilings, tilted surfaces, and 2--3 plane corners). Each plane normal is oriented toward the room interior $\mathbf{p}_{\mathrm{int}}$ inferred from the SLAM camera trajectory. To avoid falsely triggering a second plane on flush wall-mounted objects (e.g., a framed painting hanging above a sofa), we apply a tight secondary-plane contact guard ($d_{\mathrm{gap}} \le 8.5\,\text{cm}$ when the primary plane is flush).

\subsubsection{Half-Space Seam Clipping \& Native 3DGS Hole Optimization}
We synthesize clean background Gaussians sequentially for each detected plane $p = 1 \dots P$:
\begin{enumerate}
    \item \textbf{Contact-Shadow Erosion with Corner Protection:} Original splats lying within the projected footprint of $k^*$ on plane $p$ are eroded to remove dark ambient-occlusion contact shadows, while strictly protecting previously synthesized splats ($i \ge N_{\mathrm{orig}}$) via a protection index \texttt{protect\_from\_idx} so Plane~2 never erodes Plane~1 at the baseboard corner.
    \item \textbf{Multi-View LaMa Supervision:} Five virtual cameras are placed looking along $-\mathbf{n}_p$ from the room interior; off-slab occluders are temporarily masked during rendering, and Big-LaMa~\cite{suvorov2022lama} inpaints the exposed 2D hole masks.
    \item \textbf{Half-Space Clipped Local 3DGS Refinement:} New surface-aligned Gaussians are initialized on plane $p$ inside the hole, clipped against all other orthogonal planes via half-space constraints $(\boldsymbol{\mu}_i - \mathbf{p}_{0,q})^\top \mathbf{n}_q \ge -3.5\,\text{cm}$ (creating a tight 3.5~cm baseboard overlap with zero black seam), and optimized for 160--200 iterations against the 5 inpainted views ($\sim$2.0~s for 1 plane, $\sim$2.9--3.3~s for 2 planes).
\end{enumerate}

\begin{algorithm}[t]
\caption{Stage III: Support-Aware Multi-Plane 3DGS Editing}
\label{alg:stage3}
\begin{algorithmic}[1]
\Require Purified 3DGS $\mathcal{G}$, target instance $k^*$, trajectory interior $\mathbf{p}_{\mathrm{int}}$, mode $\in \{\texttt{co\_remove}, \texttt{gravity\_drop}\}$
\Ensure Seamlessly edited 3DGS $\mathcal{G}'$
\State Detect supported dependents $\mathcal{D}(k^*)$ via vertical contact \& XY overlap ($\ge 35\%$); remove $k^*$ (and $\mathcal{D}(k^*)$ if \texttt{co\_remove})
\State Extract $P \in \{1,2,3\}$ orthogonal support planes $\{(\mathbf{n}_p, \mathbf{p}_{0,p})\}$ via sequential RANSAC on surrounding shell
\State Record $N_{\mathrm{protect}} \leftarrow |\mathcal{G}|$
\For{$p = 1 \dots P$}
    \State Erode contact-shadow rim splats on plane $p$ among indices $< N_{\mathrm{protect}}$ only
    \State Render 5 interior views; inpaint hole masks via Big-LaMa
    \State Initialize \& optimize local 3DGS splats on plane $p$ (160--200 iters) with half-space clipping $(\boldsymbol{\mu} - \mathbf{p}_{0,q})^\top \mathbf{n}_q \ge -0.035\,\text{m}$
\EndFor
\If{mode = \texttt{gravity\_drop}}
    \State Translate $\mathcal{D}(k^*)$ along $-z$ onto floor plane
\EndIf
\end{algorithmic}
\end{algorithm}

\subsection{Engineering Design, Complexity, and Real-Time Scheduling}
\label{sec:engineering}
Achieving $\sim$30~FPS RGB-D mapping alongside open-vocabulary instance understanding requires careful systems-level co-design:
\begin{itemize}
    \item \textbf{Non-Blocking Asynchronous IPC:} Rather than blocking the tracker on foundation-model inference, keyframes at stride $\Delta_{\mathrm{kf}} = 10$ are serialized over localhost TCP to an isolated Python process running FastSAM + MobileCLIP. Before starting the SLAM loop, our launcher verifies kernel-level TCP port readiness via \texttt{/proc/net/tcp} without consuming the single-session socket \texttt{accept()}, preventing first-run model-download race conditions.
    \item \textbf{Amortized Complexity of 12-d Contrastive Rendering:} Let $N \approx 1.2 \times 10^6$ denote the number of Gaussians and $P = H \times W$ the image pixel count. Full-resolution 512-d language rendering requires $O(171 \cdot P)$ channel passes per step, whereas our $1/4$-resolution 12-d contrastive rendering every 4 steps requires only $4 \times \frac{1}{16} P \times \frac{1}{4} = \frac{1}{16} P$ amortized channel-pixels per iteration---a \textbf{$>$2,700$\times$ reduction} in semantic rasterization workload.
    \item \textbf{Memory-Bounded Posterior Lifting:} Accumulating exact visibility posteriors over $K \approx 60$ instances in \texttt{float16} requires $2 N K \approx 144\,\text{MB}$ of transient GPU memory and completes in $O(N \cdot |\mathcal{T}_{\mathrm{kf}}|)$ vectorized CUDA scatter-adds ($\sim$0.33~s for 190 keyframes), eliminating both 12-d prototype superposition interference and rendered-depth translucency artifacts.
    \item \textbf{Stage-II and Stage-III Complexity:} In Stage~II, AABB pre-filtering reduces affinity-graph KD-tree queries from $O(K^2)$ to a sparse set of touching pairs ($<$0.5~s), while chunked $k$-NN ($k=12$, chunk size 200,000) keeps bilateral CRF peak RAM bounded. In Stage~III, masking off-slab Gaussians temporarily during 5-view rendering isolates each planar hole cleanly and allows 160--200 iterations of local 3DGS optimization to converge in $\sim$2--3~s.
\end{itemize}

\section{Experiments}
\label{sec:experiments}

\subsection{Experimental Setup}
\label{sec:setup}

\subsubsection{Datasets and Evaluation Protocols}
We evaluate SurfInst-GS comprehensively across both synthetic high-fidelity RGB-D sequences and noisy real-world scans:
\begin{itemize}
    \item \textbf{Replica}~\cite{straub2019replica} (8 indoor scenes: \texttt{room0}--\texttt{room2}, \texttt{office0}--\texttt{office4}; 2,000 frames/scene at $1200 \times 680$): evaluated under (i) the \textbf{DualMap Global-102 \& Per-Scene Protocol}~\cite{jiang2025dualmap} (class-averaged mIoU, frequency-weighted F-mIoU, and mAcc), (ii) the \textbf{OpenGS-Fusion Table~I Single-Query Protocol}~\cite{yang2025opengsfusion} using a single fixed global Z-score threshold ($z = 2.0$, no MLLM), (iii) \textbf{3D Instance Segmentation} (F1@25, F1@50, P@50, R@50, $\text{mIoU}_i$) and dense geometric/photometric SLAM metrics (PSNR, SSIM, Depth L1, ATE RMSE, $\text{Scale}_{p99}$), and (iv) \textbf{Interactive 3DGS Editing} on both a 32-object arbitrary-plane suite and a dedicated 10-object multi-plane corner suite.
    \item \textbf{ScanNet++}~\cite{yeshwanth2023scannetpp} (real-world high-fidelity indoor scans, \texttt{09c1414f1b} living room and \texttt{b20a261fdf} multi-desk office, combining fixed-exposure DSLR imagery with Faro laser-aligned geometry): evaluated qualitatively across the full Stage~I--III pipeline---photorealistic 3DGS reconstruction (annotated with view PSNR), lightweight Stage-II instance purification, open-vocabulary text-query heatmaps, and real-world object removal with plane inpainting.
\end{itemize}

\subsubsection{Hardware and Implementation Details}
All experiments are conducted on a single workstation equipped with an NVIDIA GeForce RTX 5090~D GPU (32~GB VRAM, driver 580.126.09), an Intel Core Ultra 9 285K CPU (24 cores), and 64~GB RAM running Ubuntu 22.04.5 LTS. The CUDA 3DGS/G-ICP SLAM backend (\texttt{gsicpslam}, Python 3.9, PyTorch 2.7.0 + CUDA 12.8) and the asynchronous semantic worker (\texttt{dualmap}, Python 3.10, PyTorch 2.14.1 + CUDA 13.0) run in isolated Conda environments over localhost TCP IPC. All online hyperparameters are fixed identically across all 8 Replica scenes: point-cloud downsampling rate $10$, keyframe threshold $0.7$, semantic stride $\Delta_{\mathrm{kf}}=10$, flatness weight $\lambda_{\mathrm{flat}}=0.4$, $s_{\min}=2\,\text{mm}$, 12-d contrastive loss weight $0.15$ every 4 iterations at $1/4$ resolution, semantic-gradient split every 600 iterations ($Q_{0.93}$, $s_{\max}\ge 1.2\,\text{cm}$, max 20,000/pass), and 1,500 final polish iterations.

\begin{table*}[!tb]
\centering
\caption{Open-Vocabulary 3D Semantic and Instance Mapping on Replica (8-Scene Mean, DualMap Global-102 Protocol). Best in \textbf{bold}, second-best \underline{underlined}.}
\label{tab:main_ov}
\resizebox{\textwidth}{!}{%
\begin{tabular}{lccccccc}
\toprule
\textbf{Method} & \textbf{3D Rep.} & \textbf{Offline Time} & \textbf{G-102 mIoU} $\uparrow$ & \textbf{G-102 F-mIoU} $\uparrow$ & \textbf{G-102 mAcc} $\uparrow$ & \textbf{Per-Scene mIoU} $\uparrow$ & \textbf{3D Inst F1@50} $\uparrow$ \\
\midrule
OpenGS-Fusion (Repro, ViT-B-16)~\cite{yang2025opengsfusion} & 3DGS + TSDF & -- & 0.0741 & 0.2173 & 0.2346 & 0.2264 & 0.1799 \\
ConceptGraphs (ICRA'24)~\cite{gu2024conceptgraphs} & Point Cloud & Offline & 0.1501 & 0.4530 & 0.2780 & -- & -- \\
HOV-SG (RSS'24)~\cite{werby2024hovsg} & Point Cloud & Offline & 0.2050 & 0.5120 & 0.3540 & -- & -- \\
DualMap (RA-L'25)~\cite{jiang2025dualmap} & Point Cloud & Online & \second{0.2538} & \second{0.5940} & \second{0.4210} & \second{0.3541} & -- \\
\midrule
SurfInst-GS (Online Stage-I Only) & 3DGS & 0~s & 0.2468 & 0.5418 & 0.4165 & -- & \second{0.4719} \\
\textbf{SurfInst-GS (Full, 4~s Lightweight)} & \textbf{3DGS} & \best{4.07~s} & \best{0.3219} & \best{0.6055} & \best{0.5082} & \best{0.4465} & \best{0.4942} \\
\bottomrule
\end{tabular}}
\end{table*}

\begin{table*}[!tb]
\centering
\caption{Single-Query 3D Open-Vocabulary Segmentation on Replica (8-Scene Mean, OpenGS-Fusion Table~I Protocol). $*$ denotes online methods reported in~\cite{yang2025opengsfusion}.}
\label{tab:single_query}
\resizebox{\textwidth}{!}{%
\begin{tabular}{lcccccl}
\toprule
\textbf{Method} & \textbf{3D Rep.} & \textbf{Online} & \textbf{mIoU (\%)} $\uparrow$ & \textbf{mAcc (\%)} $\uparrow$ & \textbf{FPS} $\uparrow$ & \textbf{Notes / Thresholding} \\
\midrule
LangSplat (CVPR'24)~\cite{qin2024langsplat} & 3DGS & No & 4.17 & 10.32 & -- & Offline distilled language field \\
ConceptFusion* (RSS'23)~\cite{jatavallabhula2023conceptfusion} & Point Cloud & Yes & 11.49 & 28.02 & 0.49 & Dense per-point CLIP projection \\
ConceptGraphs (ICRA'24)~\cite{gu2024conceptgraphs} & Point Cloud & No & 18.16 & 38.21 & -- & Offline 3D scene graph \\
OpenGaussian (NeurIPS'24)~\cite{wu2024opengaussian} & 3DGS & No & 26.39 & 44.28 & -- & Offline codebook quantization \\
OpenGS-Fusion (Repro, ViT-B-16)~\cite{yang2025opengsfusion} & 3DGS + TSDF & Yes & 18.10 & 31.04 & 1.02 & Open-source code (w/o AT-MLLM) \\
OpenGS-Fusion* (IROS'25, w/ AT-MLLM)~\cite{yang2025opengsfusion} & 3DGS + TSDF & Yes & \best{35.88} & \second{49.19} & 1.02 & Per-class MLLM adaptive threshold \\
\midrule
SurfInst-GS (Online Stage-I Only) & 3DGS Inst. & \best{Yes} & 31.08 & 45.30 & \best{$\sim$30.0} & Fixed global threshold (zero offline) \\
\textbf{SurfInst-GS (Full, +4.07~s)} & \textbf{3DGS Inst.} & +4.07~s & \second{35.40} & \best{55.13} & \best{$\sim$30.0} & Fixed global $z=2.0$ (no MLLM) \\
\bottomrule
\end{tabular}}
\end{table*}

\subsection{Open-Vocabulary 3D Semantic and Instance Mapping}
\label{sec:exp_ov}

\textbf{Global-102 and Per-Scene Semantic Mapping (Table~\ref{tab:main_ov}).}
SurfInst-GS achieves state-of-the-art performance across every open-vocabulary and 3D instance metric. Even with \emph{zero} offline processing, our online Stage-I 3DGS map (0.2468 Global-102 mIoU, 0.4719 3D Inst F1@50) already rivals the specialized point-cloud mapper DualMap~\cite{jiang2025dualmap} (0.2538 mIoU) while reconstructing a photorealistic 3DGS scene. Adding 4.07~s of lightweight Stage-II purification elevates Global-102 mIoU to \textbf{0.3219} (\textbf{+6.81~pt} over DualMap, \textbf{+24.78~pt} over OpenGS-Fusion), Global-102 F-mIoU to \textbf{0.6055}, Global-102 mAcc to \textbf{0.5082} (+8.72~pt over DualMap), Per-Scene mIoU to \textbf{0.4465} (+9.24~pt over DualMap), and 3D Instance F1@50 to \textbf{0.4942} (+31.43~pt over OpenGS-Fusion).

\textbf{Single-Query Segmentation (Table~\ref{tab:single_query}).}
Under the OpenGS-Fusion Table~I single-query protocol, SurfInst-GS attains the highest \textbf{mAcc of 55.13\%} overall---\textbf{+5.94~pt} over OpenGS-Fusion* with its proprietary per-class AT-MLLM (49.19\%) and \textbf{+24.09~pt} over the open-source OpenGS-Fusion reproduction (31.04\%)---alongside \textbf{35.40\% mIoU} (+17.30~pt vs. OpenGS-Fusion Repro, +9.01~pt vs. offline OpenGaussian) using a \emph{single fixed global Z-score threshold} ($z = 2.0$) at \textbf{$\sim$30.0~FPS} ($\sim$30$\times$ faster than OpenGS-Fusion).

\begin{figure}[!htb]
    \centering
    \includegraphics[width=\columnwidth]{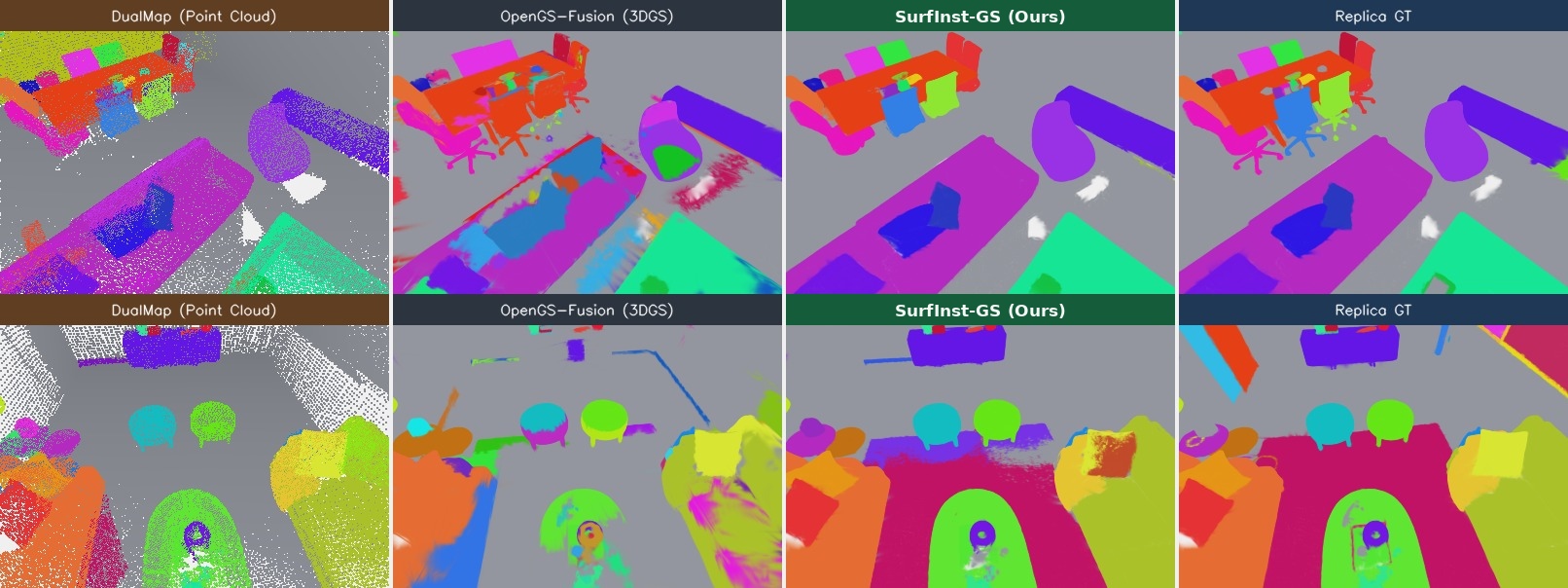}
    \caption{\textbf{Qualitative 3D instance segmentation on Replica \texttt{office3} (top) and \texttt{room0} (bottom).} Columns: DualMap (point cloud), OpenGS-Fusion (3DGS baseline), \textbf{SurfInst-GS (Ours)}, and Replica GT. Structural walls/floors/ceilings are uniformly rendered in neutral gray. DualMap exhibits point sparsity; OpenGS-Fusion fragments sofas and merges conference chairs with the table; SurfInst-GS produces crisp, complete 3DGS instances closely matching GT.}
    \label{fig:qual_inst}
\end{figure}

\begin{figure}[!htb]
    \centering
    \includegraphics[width=\columnwidth]{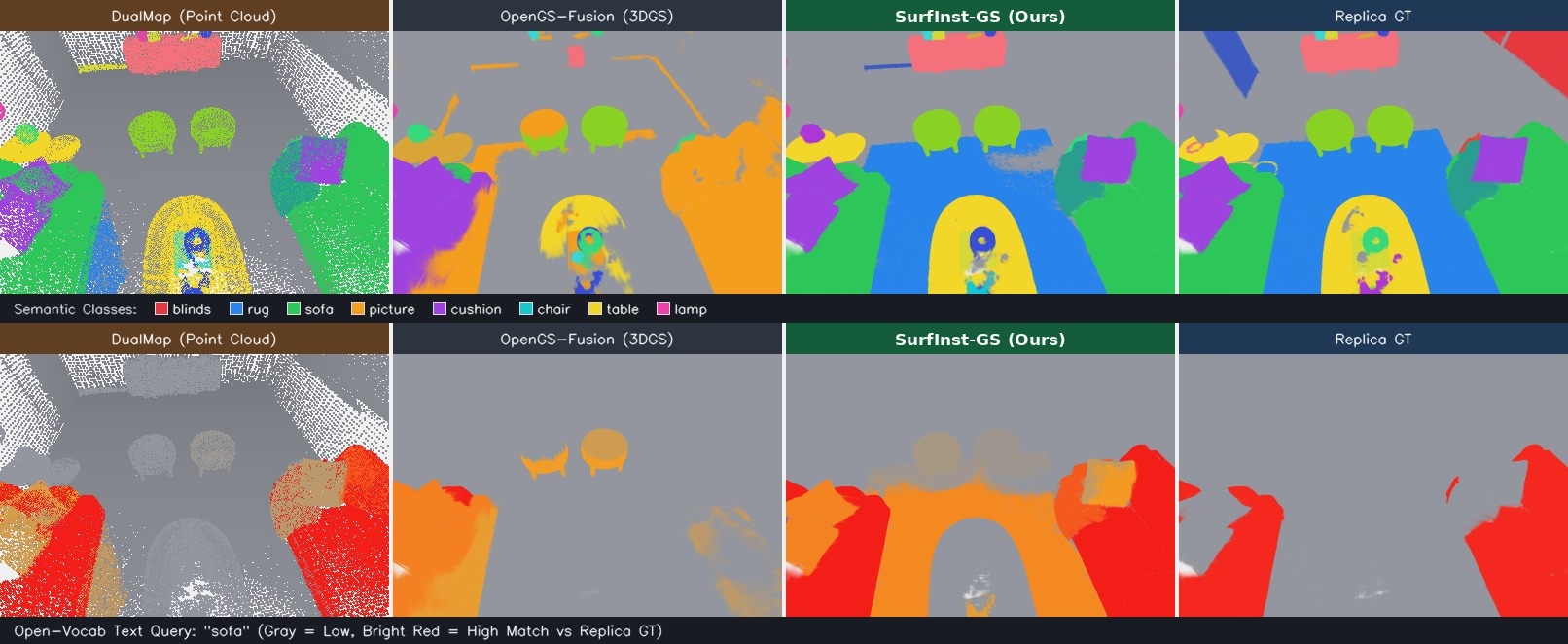}
    \caption{\textbf{Qualitative open-vocabulary 3D semantic segmentation (top) and text-query heatmap for ``sofa'' (bottom) on Replica \texttt{room0}.} SurfInst-GS accurately labels sofas, armchairs, coffee table, rug, round stools, cushions, paintings, and blinds, and isolates both sofas cleanly under text querying.}
    \label{fig:qual_ov}
\end{figure}

\textbf{Qualitative Comparisons (Figs.~\ref{fig:qual_inst}--\ref{fig:qual_ov}).}
Fig.~\ref{fig:qual_inst} compares 3D instance segmentation on \texttt{office3} and \texttt{room0}: DualMap exhibits discrete point-cloud sparsity, OpenGS-Fusion fragments large furniture and leaks across chairs, whereas SurfInst-GS yields clean, complete 3DGS silhouettes. Fig.~\ref{fig:qual_ov} shows that dual-space Z-score fusion recovers fine-grained classes and produces crisp single-query heatmaps.

\subsection{Photometric Rendering, Tracking, and Real-World Generalization}
\label{sec:exp_slam}

Table~\ref{tab:slam_sota} shows that SurfInst-GS reaches \textbf{37.37~dB PSNR}, \textbf{0.970 SSIM}, \textbf{3.81~cm Depth L1}, and \textbf{0.17~cm ATE RMSE} at $\sim$30~FPS on Replica (per-scene breakdowns are provided on our project page), surpassing closed-set semantic 3DGS SLAM methods SGS-SLAM (+3.10~dB, 75$\times$ faster) and SemGauss-SLAM (+2.87~dB, 25$\times$ faster). The 1.46~dB difference vs. pure-geometry GS-ICP-SLAM (38.83~dB) reflects shared GPU scheduling with the semantic worker during the fixed 30~FPS window and deliberate pruning of needle-like floaters via $\mathcal{L}_{\mathrm{flat}}$.

\begin{table}[!htb]
\centering
\caption{Rendering, Tracking, and Capabilities on Replica (8-Scene Mean).}
\label{tab:slam_sota}
\resizebox{\columnwidth}{!}{%
\begin{tabular}{lcccccc}
\toprule
\textbf{Method} & \textbf{PSNR} $\uparrow$ & \textbf{SSIM} $\uparrow$ & \textbf{ATE} $\downarrow$ & \textbf{FPS} $\uparrow$ & \textbf{OV} & \textbf{Edit} \\
\midrule
NICE-SLAM~\cite{zhu2022niceslam} & 24.42 & 0.809 & 1.95 & 0.3 & No & No \\
SplaTAM~\cite{keetha2024splatam} & 34.11 & 0.968 & 0.36 & 0.4 & No & No \\
SGS-SLAM~\cite{li2024sgsslam} & 34.27 & 0.973 & 0.36 & 0.4 & No & No \\
SemGauss-SLAM~\cite{zhu2024semgaussslam} & 34.50 & \second{0.974} & 0.33 & 1.2 & No & No \\
GS-ICP-SLAM~\cite{ha2024gsicpslam} & \best{38.83} & \best{0.975} & \best{0.16} & \best{$\sim$30} & No & No \\
\textbf{SurfInst-GS (Ours)} & \second{37.37} & 0.970 & \best{0.17} & \best{$\sim$30} & \best{Yes} & \best{Yes} \\
\bottomrule
\end{tabular}}
\end{table}

\begin{figure*}[!t]
    \centering
    \includegraphics[width=0.98\textwidth]{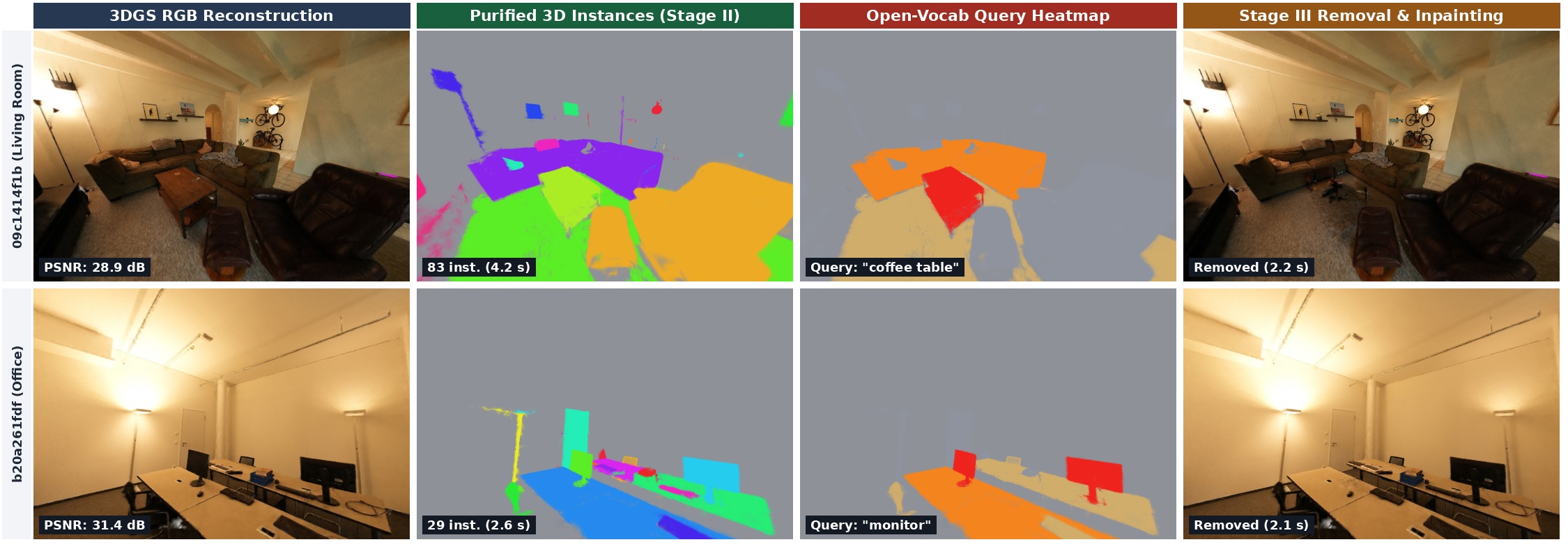}
    \caption{\textbf{End-to-end real-world qualitative generalization on ScanNet++~\cite{yeshwanth2023scannetpp}.} On both a large living room (\texttt{09c1414f1b}, top) and a multi-desk office (\texttt{b20a261fdf}, bottom), SurfInst-GS reconstructs sharp 3DGS scenes (left, view PSNR annotated), purifies 83 and 29 distinct 3D instances in 2.6--4.2~s (second), isolates open-vocabulary text queries (\texttt{"coffee table"} and \texttt{"monitor"}, third), and removes the queried real-world objects with seamless carpet/desk inpainting in 2.1--2.2~s (right).}
    \label{fig:scannet_qual}
\end{figure*}

\textbf{Real-World ScanNet++ Generalization (Fig.~\ref{fig:scannet_qual}).}
To assess end-to-end transferability beyond synthetic benchmarks, Fig.~\ref{fig:scannet_qual} demonstrates the complete Stage~I--III pipeline on two diverse real-world ScanNet++~\cite{yeshwanth2023scannetpp} indoor scans: a large living-room/dining/kitchen environment (\texttt{09c1414f1b}) and a multi-desk office (\texttt{b20a261fdf}). Without synthetic priors, SurfInst-GS reconstructs sharp photorealistic 3DGS geometry (28.9~dB and 31.4~dB view PSNR, respectively), purifies 83 and 29 clean 3D furniture instances in 4.2~s and 2.6~s (with lightweight real-scene floor-bleed suppression), localizes arbitrary open-vocabulary queries (\texttt{"coffee table"} and \texttt{"monitor"}) cleanly via dual-space Z-score heatmaps, and executes seamless real-world object removal and plane inpainting in 2.1--2.2~s.

\begin{figure*}[!t]
    \centering
    \includegraphics[width=0.96\textwidth]{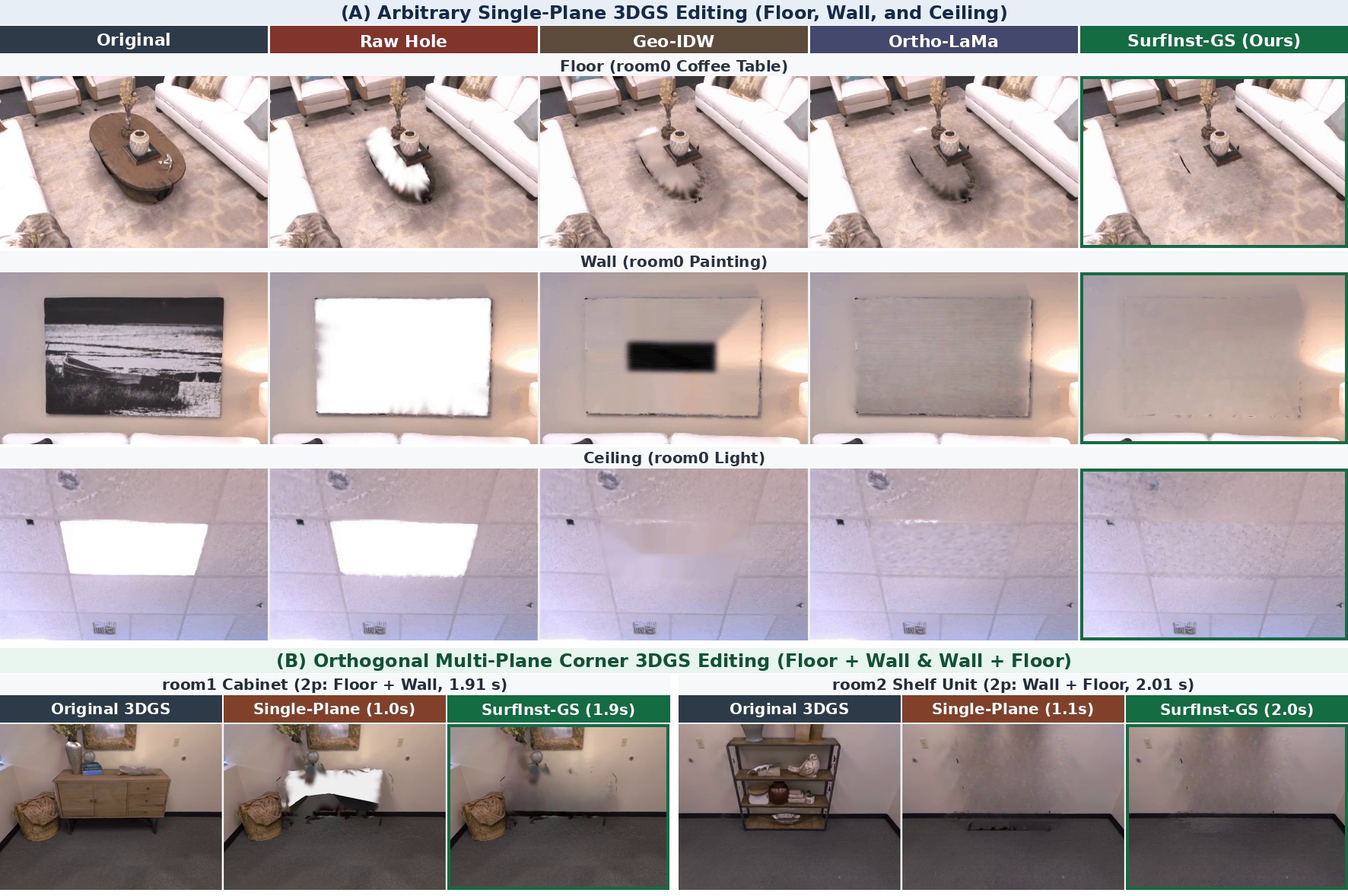}
    \caption{\textbf{Qualitative single-plane and multi-plane 3DGS scene editing.} \textbf{(A) Arbitrary Single-Plane Editing:} Across floor (\texttt{room0} coffee table), vertical wall (\texttt{room0} painting), and ceiling (\texttt{room0} light), Geo-IDW leaves dark holes or smeared blurs and Ortho-LaMa introduces striped boundary artifacts, whereas SurfInst-GS restores seamless rug patterns, wall plaster, and ceiling grids in $\sim$2.0~s. \textbf{(B) Multi-Plane Corner Editing:} On \texttt{room1} cabinet (Floor+Wall, 3 co-removed items) and \texttt{room2} shelf unit (Wall+Floor, 4 co-removed items), Single-Plane leaves gaping wall holes or dark carpet slots, whereas SurfInst-GS seals both intersecting planes and the baseboard seam in 1.9--2.0~s.}
    \label{fig:qual_edit}
\end{figure*}

\subsection{Single- and Multi-Plane 3DGS Scene Editing}
\label{sec:exp_edit}

On the 32-object arbitrary-plane suite (Table~\ref{tab:editing}), SurfInst-GS achieves \textbf{96.57\% hole alpha fill} and \textbf{0.0139 Seam L1} in $\sim$2.03~s. More decisively, on the dedicated \textbf{10-object multi-plane corner benchmark} (Table~\ref{tab:multiplane10}, comprising seven 2-plane wall+floor and three 3-plane corner wall+wall+floor objects across \texttt{room0}--\texttt{office3}), Single-Plane editing stalls at 87.30\% overall fill and only \textbf{80.71\%} secondary-plane fill (leaving gaping unpatched wall/floor cavities on large furniture such as the \texttt{room1} cabinet at 51.53\% and \texttt{office3} shelf at 43.84\%). Our Multi-Plane decomposition lifts overall fill to \textbf{98.99\% (+11.69~pt)} and secondary-plane fill to \textbf{98.66\% (+17.95~pt)} in just \textbf{2.65~s} mean runtime, visually confirmed in Fig.~\ref{fig:qual_edit}.

\begin{table}[!htb]
\centering
\caption{Arbitrary-Plane 3DGS Editing Benchmark (32 Objects across 8 Replica Scenes).}
\label{tab:editing}
\resizebox{\columnwidth}{!}{%
\begin{tabular}{lccccccc}
\toprule
\textbf{Method} & \textbf{All $\alpha$} $\uparrow$ & \textbf{Flr $\alpha$} $\uparrow$ & \textbf{W/C $\alpha$} $\uparrow$ & \textbf{Seam} $\downarrow$ & \textbf{W/C Seam} $\downarrow$ & \textbf{PSNR} $\uparrow$ & \textbf{Time (s)} $\downarrow$ \\
\midrule
Raw Delete & 26.45 & 36.81 & 17.30 & 0.0445 & 0.0660 & 100.0 & 0.00 \\
Geo-IDW & \second{91.67} & \second{87.10} & \second{95.69} & \second{0.0179} & \second{0.0212} & \best{46.53} & \best{0.09} \\
Ortho-LaMa & 85.48 & 85.79 & 85.21 & 0.0253 & 0.0350 & \second{40.37} & \second{0.62} \\
\textbf{SurfInst-GS} & \best{96.57} & \best{95.11} & \best{97.86} & \best{0.0139} & \best{0.0139} & 39.83 & 2.03/3.35 \\
\bottomrule
\end{tabular}}
\end{table}

\begin{table}[!htb]
\centering
\caption{Dedicated Multi-Plane Corner Subset Benchmark (10 Objects with 2--3 Orthogonal Support Planes, 3 Junction Views Each).}
\label{tab:multiplane10}
\resizebox{\columnwidth}{!}{%
\begin{tabular}{lcccc}
\toprule
\textbf{Method (Mean 2.30 Planes)} & \textbf{Overall $\alpha$ (\%)} $\uparrow$ & \textbf{Sec.-Plane $\alpha$ (\%)} $\uparrow$ & \textbf{Seam L1} $\downarrow$ & \textbf{Time (s)} $\downarrow$ \\
\midrule
Raw Removal (Unpatched) & 19.41 & 23.12 & -- & 0.00 \\
Single-Plane Only & 87.30 & 80.71 & \best{0.1004} & \best{1.29} \\
\textbf{Multi-Plane (Ours, 2--3p)} & \best{98.99} & \best{98.66} & 0.1087 & 2.65 \\
\midrule
\multicolumn{5}{l}{\textit{Representative Hard Corner Objects (Single-Plane $\to$ Multi-Plane Sec.-Plane $\alpha$):}} \\
\texttt{room1} Cabinet (2p: Flr+Wall) & 52.48 $\to$ \best{99.96} & 51.53 $\to$ \best{99.96} & 0.088 $\to$ 0.109 & 1.0 $\to$ 1.9 \\
\texttt{office3} Shelf (2p: Flr+Wall) & 46.97 $\to$ \best{99.72} & 43.84 $\to$ \best{99.85} & 0.095 $\to$ 0.112 & 1.3 $\to$ 2.5 \\
\texttt{office2} Chair (3p: 2W+Flr) & 76.52 $\to$ \best{93.57} & 69.77 $\to$ \best{90.92} & 0.102 $\to$ 0.110 & 1.4 $\to$ 3.1 \\
\bottomrule
\end{tabular}}
\end{table}

\subsection{Controlled Ablation Studies}
\label{sec:ablation}

\begin{figure}[!htb]
    \centering
    \includegraphics[width=\columnwidth]{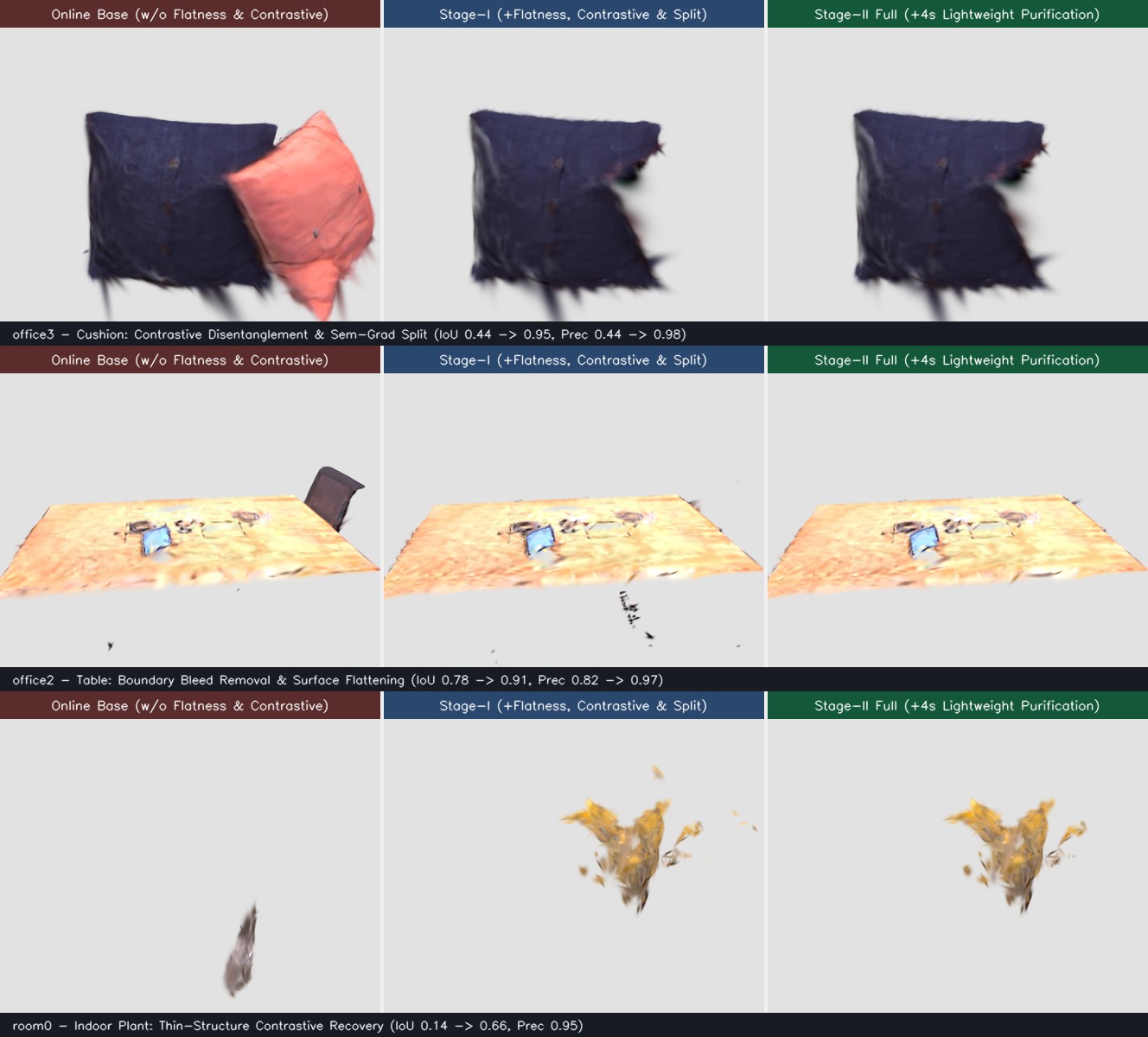}
    \caption{\textbf{Stage-I qualitative ablation on isolated 3DGS objects.} Online Base merges two cushions in \texttt{office3} (IoU 0.44), leaks a chair backrest onto the \texttt{office2} table (IoU 0.78), and loses the thin \texttt{room0} plant foliage (IoU 0.14). Stage-I cleanly disentangles and recovers all three (IoU 0.95 / 0.91 / 0.66), while Stage-II erases remaining stray specks.}
    \label{fig:ablation_s1}
\end{figure}

\textbf{Stage-I Coupling Ablation (Table~\ref{tab:ablation}, Fig.~\ref{fig:ablation_s1}).}
Adding $\mathcal{L}_{\mathrm{flat}}$ ((a) $\to$ (b)) improves PSNR (+0.39~dB), Depth L1 (-0.22~cm), $\text{Scale}_{p99}$ (5.03 $\to$ 4.55~cm), and F1@25 (+4.27~pt). Adding the 12-d contrastive field without splitting (c) lifts R@50 by +3.57~pt (0.6429 $\to$ 0.6786) but induces cross-boundary gradient conflict (Depth L1 degrades $7.66 \to 8.21$~cm). Enabling \emph{Semantic-Gradient Native Splitting} (d) resolves this conflict completely (-0.53~cm Depth L1, tightest 4.33~cm $\text{Scale}_{p99}$, F1@50 0.6441), and Fig.~\ref{fig:ablation_s1} visually demonstrates clean disentanglement of adjacent cushions, chair-table bleed, and thin plant foliage.

\begin{table}[!htb]
\centering
\caption{Controlled Stage-I Incremental Module Ablation on Replica \texttt{room0}.}
\label{tab:ablation}
\resizebox{\columnwidth}{!}{%
\begin{tabular}{lcccccccc}
\toprule
\textbf{Config} & \textbf{PSNR} & \textbf{D-L1} & \textbf{S$_{p99}$} & \textbf{F1@25} & \textbf{F1@50} & \textbf{P@50} & \textbf{R@50} & \textbf{mIoU$_i$} \\
\midrule
(a) Base & 33.64 & 7.88 & 5.03 & 0.7414 & 0.6372 & 0.6316 & 0.6429 & 0.5594 \\
(b) +$\mathcal{L}_{\mathrm{flat}}$ & \best{34.03} & \best{7.66} & 4.55 & \second{0.7841} & 0.6429 & \second{0.6429} & 0.6429 & \second{0.5696} \\
(c) +12-d & 33.73 & 8.21 & 4.52 & 0.7549 & 0.6387 & 0.6032 & \best{0.6786} & 0.5489 \\
(d) +Split & \second{33.86} & \second{7.68} & \best{4.33} & 0.7537 & \second{0.6441} & 0.6129 & \best{0.6786} & 0.5511 \\
\textbf{(e) Full} & \second{33.86} & \second{7.68} & \best{4.33} & \best{0.7898} & \best{0.6609} & \best{0.6441} & \best{0.6786} & \best{0.5810} \\
\bottomrule
\end{tabular}}
\end{table}

\begin{figure}[!htb]
    \centering
    \includegraphics[width=\columnwidth]{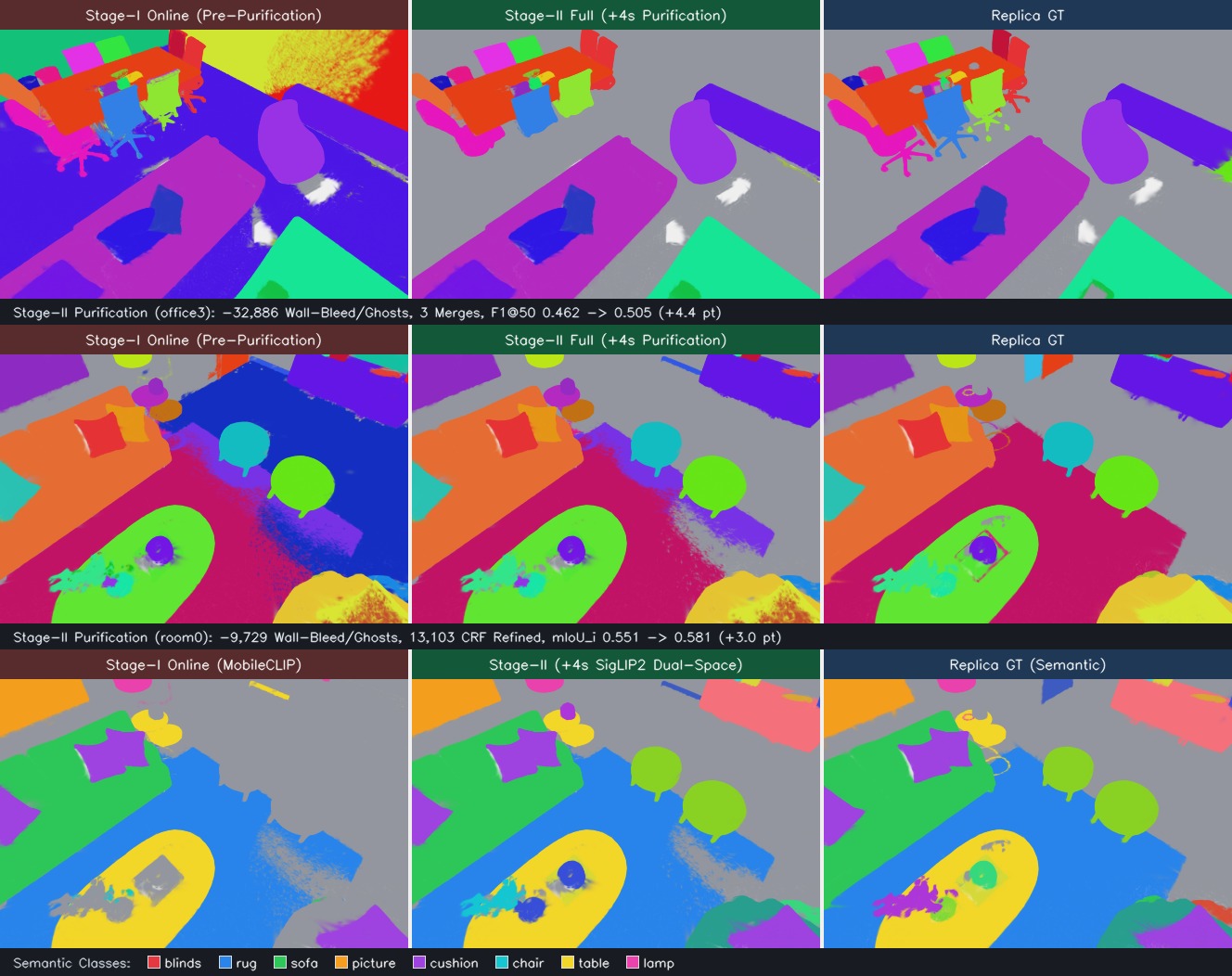}
    \caption{\textbf{Stage-II controlled same-geometry qualitative ablation.} On the exact same Stage-I 3DGS geometry, 4~s lightweight purification eliminates 32,886 wall-bleed/ghost splats in \texttt{office3} (top, F1@50 $0.462 \to 0.505$), removes the leaked floor plane in \texttt{room0} (middle, $\text{mIoU}_i$ $0.551 \to 0.581$), and recovers missed round stools and blinds in open-vocabulary semantics (bottom).}
    \label{fig:ablation_s2}
\end{figure}

\textbf{Stage-II Step-Wise Ablation across All 8 Scenes (Table~\ref{tab:stage2_stepwise}, Fig.~\ref{fig:ablation_s2}).}
Table~\ref{tab:stage2_stepwise} isolates the orthogonal contribution of each Stage-II step:
\begin{itemize}
    \item \textbf{Step~1 (Top-3 HD SigLIP2 + Dual-Space):} Produces the dominant semantic leap, boosting Global-102 mIoU by \textbf{+7.22~pt} (0.2369 $\to$ 0.3091), Global-102 mAcc by \textbf{+10.20~pt} (0.4120 $\to$ 0.5140), and Per-Scene mIoU by \textbf{+4.30~pt} (0.3775 $\to$ 0.4205) with zero geometry modification.
    \item \textbf{Step~2 (BG Soft Demotion + Affinity Merge):} Consolidates fragmented objects (mean instance count $41.88 \to 39.13$) and lifts P@50 by \textbf{+1.85~pt} (0.4387 $\to$ 0.4572) and F1@25 by +0.99~pt.
    \item \textbf{Step~3 (3D CC Ghost Removal + Bilateral CRF):} Delivers the largest 3D instance topology gain, raising F1@50 by \textbf{+1.66~pt} (0.4776 $\to$ 0.4942), R@50 by \textbf{+1.69~pt}, $\text{mIoU}_i$ by \textbf{+1.62~pt}, Global-102 mIoU by \textbf{+1.12~pt} (to 0.3219), and Per-Scene mIoU by \textbf{+2.65~pt} (to 0.4465), visually confirmed in Fig.~\ref{fig:ablation_s2}.
\end{itemize}

\begin{table}[!htb]
\centering
\caption{Stage-II Step-Wise Ablation across All 8 Replica Scenes (Identical Stage-I 3DGS Geometry).}
\label{tab:stage2_stepwise}
\resizebox{\columnwidth}{!}{%
\begin{tabular}{lcccccccc}
\toprule
\textbf{Variant} & \textbf{\#Inst} & \textbf{F1@25} & \textbf{F1@50} & \textbf{P@50} & \textbf{mIoU$_i$} & \textbf{G-102} & \textbf{mAcc} & \textbf{PS} \\
\midrule
(s0) Stage-I & 41.9 & 0.6468 & 0.4719 & 0.4387 & 0.4738 & 0.2369 & 0.4120 & 0.3775 \\
(s1) +SigLIP2 & 41.9 & 0.6468 & 0.4719 & 0.4387 & 0.4738 & 0.3091 & \best{0.5140} & \second{0.4205} \\
(s2) +BG/Mrg & 39.1 & \second{0.6567} & \second{0.4776} & \second{0.4572} & 0.4674 & \second{0.3107} & \second{0.5104} & 0.4200 \\
\textbf{(s3) +CC/CRF} & \textbf{39.1} & \best{0.6630} & \best{0.4942} & \best{0.4738} & \best{0.4836} & \best{0.3219} & 0.5082 & \best{0.4465} \\
\bottomrule
\end{tabular}}
\end{table}

\textbf{Embedding Dimension Sensitivity ($D \in \{6, 12, 24\}$, Table~\ref{tab:dim_ablation}).}
Table~\ref{tab:dim_ablation} validates our choice of $D=12$ on Replica \texttt{room0}. Contrastive rendering latency scales linearly with $D/3$ rasterization passes ($4.64 \to 9.13 \to 18.14$~ms/iter). At $D=6$, packing $\sim$60 prototypes onto $\mathbb{S}^5$ induces angular crowding, dropping F1@50 by 4.76~pt ($0.6441 \to 0.5965$). Conversely, doubling to $D=24$ doubles contrastive pass latency, consumes +1.26~GB extra allocated VRAM, and reduces the number of online optimization steps completed within the real-time tracking budget, hurting strict instance accuracy (F1@50 $-5.28$~pt, $\text{mIoU}_i$ $-2.01$~pt). Thus, $D=12$ achieves the clear Pareto optimum across accuracy, speed, and memory.

\begin{table}[!t]
\centering
\caption{Embedding Dimension Sensitivity ($D \in \{6, 12, 24\}$) on \texttt{room0}.}
\label{tab:dim_ablation}
\resizebox{\columnwidth}{!}{%
\begin{tabular}{ccccccccc}
\toprule
\textbf{Dim $D$} & \textbf{PSNR} & \textbf{D-L1} & \textbf{S$_{p99}$} & \textbf{F1@25} & \textbf{F1@50} & \textbf{mIoU$_i$} & \textbf{ms/it} & \textbf{VRAM} \\
\midrule
$D=6$ & 33.70 & \second{7.77} & 4.68 & \best{0.7804} & \second{0.5965} & \second{0.5453} & \best{4.64} & \best{5.13} \\
\textbf{$D=12$} & \second{33.86} & \best{7.68} & \second{4.33} & 0.7537 & \best{0.6441} & \best{0.5511} & \second{9.13} & \second{5.69} \\
$D=24$ & \best{34.02} & 7.82 & \best{4.04} & \second{0.7562} & 0.5913 & 0.5310 & 18.14 & 6.95 \\
\bottomrule
\end{tabular}}
\end{table}

\textbf{Global Z-Score Threshold Sensitivity (Table~\ref{tab:z_ablation}).}
Table~\ref{tab:z_ablation} evaluates the precision-recall trade-off of our single fixed global Z-score threshold $z$ across all 8 Replica scenes. At $z=1.0$, recall-dominated mAcc reaches 73.12\% while mIoU drops to 17.40\% due to false-positive foreground matches. Increasing $z$ to $2.0$ yields the optimal balance for SurfInst-GS Full (\textbf{35.40\% mIoU} and \textbf{55.13\% mAcc}), outperforming Stage-I Online by +4.81~pt mIoU and +9.83~pt mAcc at the exact same threshold without requiring any per-class MLLM tuning.

\begin{table}[!t]
\centering
\caption{Global Z-Score Threshold Sensitivity ($z \in \{1.0, 1.5, 2.0, 2.5\}$) on Replica 8 Scenes (OpenGS-Fusion Table~I Single-Query Protocol).}
\label{tab:z_ablation}
\resizebox{\columnwidth}{!}{%
\begin{tabular}{ccccc}
\toprule
\multirow{2}{*}{\textbf{Global Threshold $z$}} & \multicolumn{2}{c}{\textbf{Stage-I Online (MobileCLIP)}} & \multicolumn{2}{c}{\textbf{SurfInst-GS Full (+4.07~s)}} \\
\cmidrule(lr){2-3} \cmidrule(lr){4-5}
 & \textbf{mIoU (\%)} $\uparrow$ & \textbf{mAcc (\%)} $\uparrow$ & \textbf{mIoU (\%)} $\uparrow$ & \textbf{mAcc (\%)} $\uparrow$ \\
\midrule
$z = 1.0$ & 15.94 & \best{70.13} & 17.40 & \best{73.12} \\
$z = 1.5$ & 28.13 & \second{59.23} & 30.46 & \second{62.39} \\
\textbf{$z = 2.0$ (default)} & \second{30.59} & 45.30 & \best{35.40} & 55.13 \\
$z = 2.5$ & \best{31.08} & 39.14 & \second{33.75} & 47.05 \\
\bottomrule
\end{tabular}}
\end{table}

\subsection{Runtime, Peak Memory, and Efficiency Analysis}
\label{sec:efficiency}

Table~\ref{tab:vram} reports measured peak GPU VRAM and CPU RAM across all three stages on \texttt{room0}. Even with both Stage-I processes running concurrently on a single GPU, combined peak VRAM is \textbf{15.97~GB} (8.13~GB SLAM + 7.84~GB async semantic worker), fitting comfortably on a single 24~GB consumer GPU (e.g., RTX 3090/4090). Stage-II purification peaks at only \textbf{8.12~GB} VRAM and runs in \textbf{4.07~s} mean algorithm time (Step~1 Top-3 SigLIP2: $\sim$2.7~s; Step~2 BG/affinity: $\sim$0.4~s; Step~3 3D CC/CRF: $\sim$1.0~s). Interactive Stage-III editing requires under \textbf{1.7~GB} peak VRAM and completes in 2.03--2.65~s. To support downstream robotics and AR workflows, all three stages are integrated into an open-source browser-based Viser interactive studio (\texttt{scripts/run\_viser\_studio.sh}), allowing users to inspect photorealistic RGB, 3D instances, and open-vocabulary text-query heatmaps in real time and trigger click- or prompt-driven single-/multi-plane editing on a single 24~GB workstation without cloud APIs.

\begin{table}[!t]
\centering
\caption{Measured Runtime, Peak GPU VRAM, and Peak CPU RAM Profile on Replica \texttt{room0} (RTX 5090~D, 32~GB).}
\label{tab:vram}
\resizebox{\columnwidth}{!}{%
\begin{tabular}{lcccc}
\toprule
\textbf{Pipeline Stage / Process} & \textbf{Algorithm Time} & \textbf{Peak VRAM} & \textbf{Peak RAM} & \textbf{Notes} \\
\midrule
Stage~I: SLAM (\texttt{gsicpslam}) & $\sim$30~FPS & 8.13~GB & 16.07~GB & 1.25M splats + 12-d field \\
Stage~I: Worker (\texttt{dualmap}) & 450~ms/KF & 7.84~GB & 6.46~GB & Async FastSAM+MobileCLIP \\
\textbf{Stage~I Combined Online} & $\sim$30~FPS & \textbf{15.97~GB} & \textbf{22.26~GB} & Fits single 24~GB GPU \\
\midrule
Stage~II: Lightweight Purification & \textbf{4.07~s} (mean) & \textbf{8.12~GB} & \textbf{8.34~GB} & 6.76~GB PyTorch alloc \\
Stage~III: Single-Plane Editing & \textbf{2.03~s} (mean) & \textbf{1.69~GB} & \textbf{2.41~GB} & 0.96~GB PyTorch alloc \\
Stage~III: Multi-Plane Editing & \textbf{2.65~s} (mean) & \textbf{1.67~GB} & \textbf{2.56~GB} & 0.95~GB PyTorch alloc \\
\bottomrule
\end{tabular}}
\end{table}

\subsection{Limitations and Failure Cases}
\label{sec:limitations}

\begin{figure}[!t]
    \centering
    \includegraphics[width=\columnwidth]{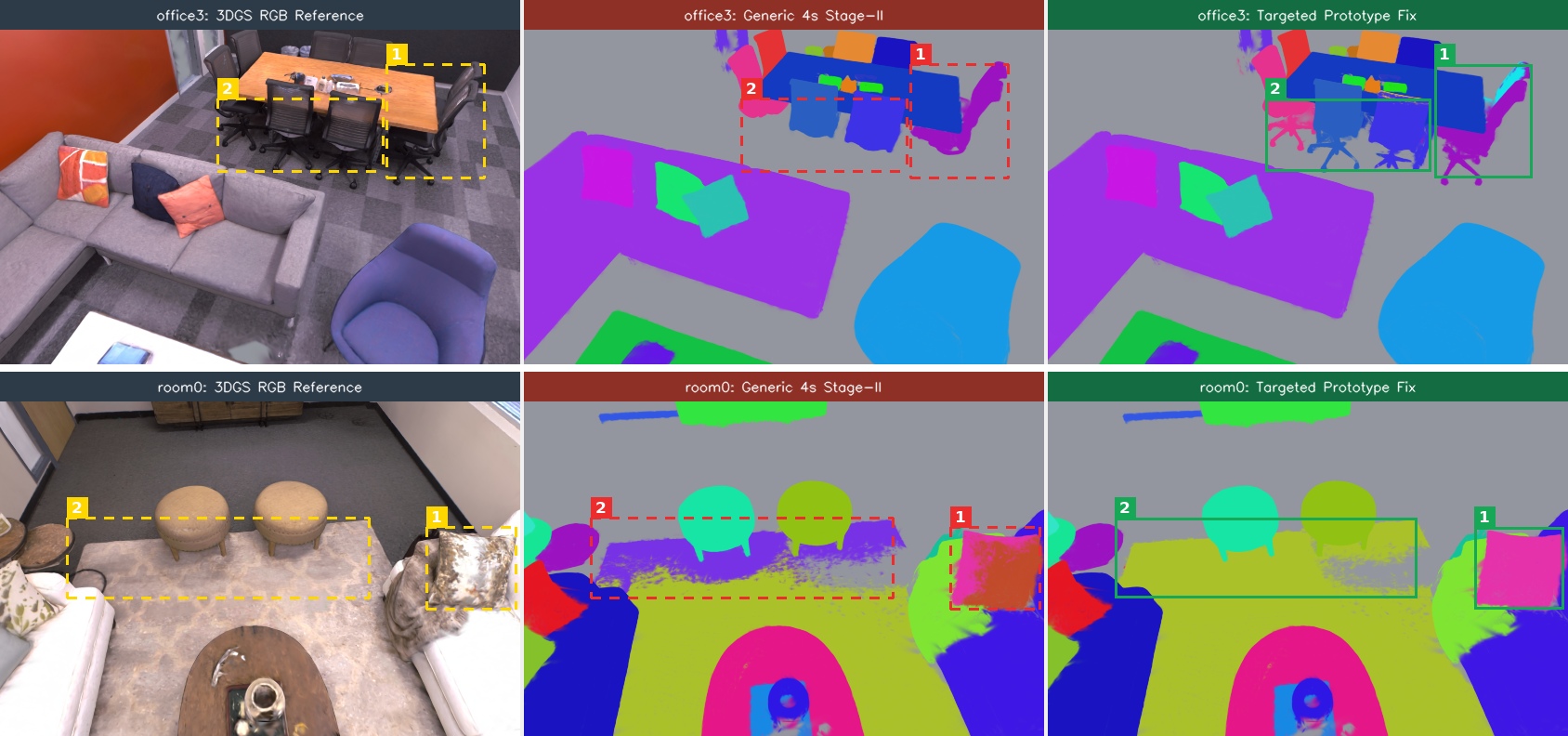}
    \caption{\textbf{Representative Stage-II failure cases and targeted prototype refinements (qualitative diagnostic study).} Columns: 3DGS RGB reference, generic 4.07~s Stage-II (red dashed callouts), and targeted prototype fix (green solid callouts). \textbf{Top (\texttt{office3}):} Our generic 4.07~s pipeline occasionally over-merges closely spaced identical chairs \textbf{[1]} and erodes thin metallic chair/table legs into background \textbf{[2]}; targeted co-visibility un-merging and foreground-protected leg recovery cleanly separate the chairs and restore complete 5-star legs without disturbing surrounding furniture. \textbf{Bottom (\texttt{room0}):} Residual two-instance label mixing on the right sofa cushion \textbf{[1]} and an unmerged split rug strip behind the round stools \textbf{[2]} are cleanly unified via localized surface-consistent refinement. All quantitative tables strictly retain the universal 4.07~s pipeline.}
    \label{fig:limitation_fix}
\end{figure}

SurfInst-GS exhibits four primary limitations that motivate ongoing research: (1) \textbf{Fine-Grained Topology Edge Cases in Generic 4~s Purification (Fig.~\ref{fig:limitation_fix}):} Because our reported Stage-II pipeline prioritizes a single universal, zero-tuning 4.07~s formulation across all scenes, two localized artifacts can still arise: in \texttt{office3}, closely placed identical office chairs can be over-merged by static appearance-geometry affinity while thin metallic chair/table legs near the floor are eroded into background; in \texttt{room0}, view-dependent 2D mask jitter leaves dual-instance label mixing on the right-side sofa cushion and leaves the partially occluded rug split into two unmerged segments. As illustrated qualitatively in Fig.~\ref{fig:limitation_fix}, targeted prototype refinements (co-visibility exclusion, thin-leg protection, and localized surface-consistent relabeling) cleanly resolve both scenes without degrading surrounding objects; encapsulating these heuristics into a fully generalizable, side-effect-free module across arbitrary sequences remains part of our active work. (2) \textbf{Severe Depth Noise in Real-World Scans:} In real-world handheld RGB-D sequences with severe depth holes and motion blur, fixed-tolerance ($\delta_d = 4.5\,\text{cm}$) visibility lifting can suffer from noisy projection matching; incorporating per-pixel depth uncertainty weighting would improve robustness. (3) \textbf{Non-Planar Architectural Backgrounds:} Sequential orthogonal RANSAC excels on man-made indoor architecture (floors, walls, ceilings, corners), whereas curved pillars or dense clutter directly behind a removed object can challenge planar LaMa projections. (4) \textbf{Dynamic Scenes:} Although our Gaussian model supports online free-space dynamic carving, systematic evaluation of moving humans and articulated furniture in dynamic benchmarks (e.g., TUM RGB-D and Bonn) remains an important future extension.

\FloatBarrier
\section{Conclusion}
\label{sec:conclusion}

We presented \textbf{SurfInst-GS}, a unified RGB-D 3D Gaussian Splatting SLAM framework that achieves real-time photorealistic mapping, state-of-the-art open-vocabulary 3D instance understanding, and interactive multi-plane scene editing without heavy per-Gaussian language distillation or MLLM post-processing. By decoupling geometry-aligned instance separation (via surface flatness regularization, a compact 12-d unit-sphere contrastive field, semantic-gradient native splitting, and 0.33~s exact sensor-depth visibility lifting at $\sim$30~FPS) from 4.07~s lightweight multi-view purification (Top-3 HD SigLIP2 dual-space lifting, structural background demotion, single-formula affinity merging, and 3D CC + bilateral CRF), SurfInst-GS achieves 37.37~dB PSNR, 0.3219 Global-102 mIoU, and 55.13\% single-query mAcc (\#1 overall) at $\sim$30$\times$ the speed of OpenGS-Fusion. Furthermore, orthogonal 1--3 support-plane decomposition with half-space seam clipping and support-graph co-editing enables seamless 2--3~s native 3DGS editing across arbitrary planes and room corners. In future work, we plan to extend SurfInst-GS to dynamic real-world environments, curved non-planar inpainting priors, and closed-loop language-guided robotic manipulation.

\balance
\bibliographystyle{IEEEtran}
\bibliography{references}

@article{kerbl20233dgs,
  title     = {3D Gaussian Splatting for Real-Time Radiance Field Rendering},
  author    = {Kerbl, Bernhard and Kopanas, Georgios and Leimk{\"u}hler, Thomas and Drettakis, George},
  journal   = {ACM Trans. Graph.},
  volume    = {42},
  number    = {4},
  pages     = {1--14},
  year      = {2023}
}

@inproceedings{huang20242dgs,
  title     = {2D Gaussian Splatting for Geometrically Accurate Radiance Fields},
  author    = {Huang, Binbin and Yu, Zehao and Chen, Anpei and Geiger, Andreas and Gao, Shenghua},
  booktitle = {Proc. ACM SIGGRAPH},
  pages     = {1--11},
  year      = {2024}
}

@inproceedings{zhu2022niceslam,
  title     = {NICE-SLAM: Neural Implicit Scalable Encoding for SLAM},
  author    = {Zhu, Zihan and Peng, Songyou and Larsson, Viktor and Xu, Weiwei and Bao, Hujun and Cui, Zhaopeng and Oswald, Martin R. and Pollefeys, Marc},
  booktitle = {Proc. IEEE/CVF Conf. Comput. Vis. Pattern Recognit. (CVPR)},
  pages     = {12786--12796},
  year      = {2022}
}

@inproceedings{johari2023eslam,
  title     = {ESLAM: Dense Dense-RGBD SLAM with Multi-Scale Feature Planes},
  author    = {Johari, Mohammad Mahdi and Carta, Camilla and Fleuret, Fran{\c{c}}ois},
  booktitle = {Proc. IEEE/CVF Conf. Comput. Vis. Pattern Recognit. (CVPR)},
  pages     = {13108--13118},
  year      = {2023}
}

@inproceedings{wang2023coslam,
  title     = {Co-SLAM: Joint Coordinate and Sparse Parametric Encodings for Neural Real-Time SLAM},
  author    = {Wang, Hengyi and Wang, Jingwen and Agapito, Lourdes},
  booktitle = {Proc. IEEE/CVF Conf. Comput. Vis. Pattern Recognit. (CVPR)},
  pages     = {13293--13302},
  year      = {2023}
}

@inproceedings{sandstrom2023pointslam,
  title     = {Point-SLAM: Dense Neural Point Cloud-Based SLAM},
  author    = {Sandstr{\"o}m, Erik and Li, Yue and Van Gool, Luc and Oswald, Martin R.},
  booktitle = {Proc. IEEE/CVF Int. Conf. Comput. Vis. (ICCV)},
  pages     = {18433--18444},
  year      = {2023}
}

@inproceedings{keetha2024splatam,
  title     = {SplaTAM: Splat, Track \& Map 3D Gaussians for Dense RGB-D SLAM},
  author    = {Keetha, Nikhil and Karhade, Jay and Jatavallabhula, Krishna Murthy and Yang, Gengshan and Scherer, Sebastian and Ramanan, Deva and Luiten, Jonathon},
  booktitle = {Proc. IEEE/CVF Conf. Comput. Vis. Pattern Recognit. (CVPR)},
  pages     = {21357--21366},
  year      = {2024}
}

@inproceedings{matsuki2024monogs,
  title     = {Gaussian Splatting SLAM},
  author    = {Matsuki, Hidenobu and Murai, Riku and Kelly, Paul H. J. and Davison, Andrew J.},
  booktitle = {Proc. IEEE/CVF Conf. Comput. Vis. Pattern Recognit. (CVPR)},
  pages     = {18039--18048},
  year      = {2024}
}

@inproceedings{yan2024gsslam,
  title     = {GS-SLAM: Dense Visual SLAM with 3D Gaussian Splatting},
  author    = {Yan, Chi and Qu, Delin and Xu, Dan and Zhao, Bin and Wang, Zhigang and Wang, Dong and Li, Xuelong},
  booktitle = {Proc. IEEE/CVF Conf. Comput. Vis. Pattern Recognit. (CVPR)},
  pages     = {19595--19604},
  year      = {2024}
}

@inproceedings{huang2024photoslam,
  title     = {Photo-SLAM: Real-Time Simultaneous Localization and Photorealistic Mapping for Monocular, Stereo, and RGB-D Cameras},
  author    = {Huang, Huajian and Li, Longwei and Cheng, Hui and Yeung, Sai-Kit},
  booktitle = {Proc. IEEE/CVF Conf. Comput. Vis. Pattern Recognit. (CVPR)},
  pages     = {21584--21593},
  year      = {2024}
}

@inproceedings{ha2024gsicpslam,
  title     = {RGBD GS-ICP SLAM},
  author    = {Ha, Seongbo and Yeon, Jiung and Yu, Hyeonwoo},
  booktitle = {Proc. Eur. Conf. Comput. Vis. (ECCV)},
  pages     = {180--197},
  year      = {2024}
}

@inproceedings{li2024sgsslam,
  title     = {SGS-SLAM: Semantic Gaussian Splatting for Neural Dense SLAM},
  author    = {Li, Mingrui and Liu, Shuhong and Zhou, Heng and Zhu, Guohao and Cheng, Na and Deng, Tianchen and Wang, Hongyu},
  booktitle = {Proc. Eur. Conf. Comput. Vis. (ECCV)},
  pages     = {163--179},
  year      = {2024}
}

@article{zhu2024semgaussslam,
  title     = {SemGauss-SLAM: Dense Semantic Gaussian Splatting SLAM},
  author    = {Zhu, Siting and Qin, Renjie and Wang, Guangming and Liu, Jiuming and Wang, Hesheng},
  journal   = {arXiv preprint arXiv:2403.07494},
  year      = {2024}
}

@article{ji2024nedsslam,
  title     = {NEDS-SLAM: A Neural Explicit Dense Semantic SLAM Framework Using 3D Gaussian Splatting},
  author    = {Ji, Yiming and Liu, Yang and Xie, Guanghu and Ma, Boyu and Xie, Zongwu and Liu, Hong},
  journal   = {IEEE Robot. Autom. Lett. (RA-L)},
  volume    = {9},
  number    = {10},
  pages     = {8778--8785},
  year      = {2024}
}

@inproceedings{koide2021fastgicp,
  title     = {Voxelized GICP for Fast and Accurate 3D Point Cloud Registration},
  author    = {Koide, Kenji and Yokozuka, Masashi and Oishi, Shuji and Banno, Atsuhiko},
  booktitle = {Proc. IEEE Int. Conf. Robot. Autom. (ICRA)},
  pages     = {11054--11059},
  year      = {2021}
}

@inproceedings{segal2009gicp,
  title     = {Generalized-ICP},
  author    = {Segal, Aleksandr and Haehnel, Dirk and Thrun, Sebastian},
  booktitle = {Proc. Robot.: Sci. Syst. (RSS)},
  year      = {2009}
}

@inproceedings{newcombe2011kinectfusion,
  title     = {KinectFusion: Real-Time Dense Surface Mapping and Tracking},
  author    = {Newcombe, Richard A. and Izadi, Shahram and Hilliges, Otmar and Molyneaux, David and Kim, David and Davison, Andrew J. and Kohi, Pushmeet and Shotton, Jamie and Hodges, Steve and Fitzgibbon, Andrew},
  booktitle = {Proc. IEEE Int. Symp. Mixed Augmented Reality (ISMAR)},
  pages     = {127--136},
  year      = {2011}
}

@inproceedings{mccormac2017semanticfusion,
  title     = {SemanticFusion: Dense 3D Semantic Mapping with Convolutional Neural Networks},
  author    = {McCormac, John and Handa, Ankur and Davison, Andrew and Leutenegger, Stefan},
  booktitle = {Proc. IEEE Int. Conf. Robot. Autom. (ICRA)},
  pages     = {4628--4635},
  year      = {2017}
}

@inproceedings{mccormac2018fusionpp,
  title     = {Fusion++: Volumetric Object-Level SLAM},
  author    = {McCormac, John and Clark, Ronald and Bloesch, Michael and Davison, Andrew and Leutenegger, Stefan},
  booktitle = {Proc. Int. Conf. 3D Vis. (3DV)},
  pages     = {32--41},
  year      = {2018}
}

@inproceedings{jatavallabhula2023conceptfusion,
  title     = {ConceptFusion: Open-Set Multimodal 3D Mapping},
  author    = {Jatavallabhula, Krishna Murthy and Kuwajerwala, Alihusein and Gu, Qiao and Omama, Mohd and Chen, Tao and Maalouf, Alaa and Li, Shuang and Iyer, Ganesh and Saryazdi, Soroush and Keetha, Nikhil and Tewari, Ayush and Tenenbaum, Joshua B. and de Melo, Celso Miguel and Krishna, Madhava and Paull, Liam and Shkurti, Florian and Torralba, Antonio},
  booktitle = {Proc. Robot.: Sci. Syst. (RSS)},
  year      = {2023}
}

@inproceedings{gu2024conceptgraphs,
  title     = {ConceptGraphs: Open-Vocabulary 3D Scene Graphs for Perception and Planning},
  author    = {Gu, Qiao and Kuwajerwala, Ali and Morin, Sacha and Jatavallabhula, Krishna Murthy and Sen, Bipasha and Agarwal, Aditya and Rivera, Corban and Paul, William and Ellis, Kirsty and Chellappa, Rama and Gan, Chuang and de Melo, Celso Miguel and Tenenbaum, Joshua B. and Torralba, Antonio and Shkurti, Florian and Paull, Liam},
  booktitle = {Proc. IEEE Int. Conf. Robot. Autom. (ICRA)},
  pages     = {5021--5028},
  year      = {2024}
}

@inproceedings{werby2024hovsg,
  title     = {Hierarchical Open-Vocabulary 3D Scene Graphs for Language-Grounded Robot Navigation},
  author    = {Werby, Abdelrhman and Huang, Chenguang and B{\"u}chner, Martin and Valada, Abhinav and Burgard, Wolfram},
  booktitle = {Proc. Robot.: Sci. Syst. (RSS)},
  year      = {2024}
}

@article{jiang2025dualmap,
  title     = {DualMap: Online Open-Vocabulary Semantic Mapping for Natural Language Navigation in Dynamic Changing Scenes},
  author    = {Jiang, Jiajun and Zhu, Yiming and Wu, Zirui and Song, Jie},
  journal   = {IEEE Robot. Autom. Lett. (RA-L)},
  year      = {2025}
}

@inproceedings{yang2025opengsfusion,
  title     = {OpenGS-Fusion: Open-Vocabulary Dense Mapping with Hybrid 3D Gaussian Splatting for Refined Object-Level Understanding},
  author    = {Yang, Dianyi and Gao, Yu and Wang, Xihan and Yue, Yufeng and Yang, Yi and Fu, Mengyin},
  booktitle = {Proc. IEEE/RSJ Int. Conf. Intell. Robots Syst. (IROS)},
  year      = {2025}
}

@inproceedings{peng2023openscene,
  title     = {OpenScene: 3D Scene Understanding with Open Vocabularies},
  author    = {Peng, Songyou and Genova, Kyle and Jiang, Chiyu and Tagliasacchi, Andrea and Pollefeys, Marc and Funkhouser, Thomas},
  booktitle = {Proc. IEEE/CVF Conf. Comput. Vis. Pattern Recognit. (CVPR)},
  pages     = {815--824},
  year      = {2023}
}

@inproceedings{kerr2023lerf,
  title     = {LERF: Language Embedded Radiance Fields},
  author    = {Kerr, Justin and Kim, Chung Min and Goldberg, Ken and Kanazawa, Angjoo and Tancik, Matthew},
  booktitle = {Proc. IEEE/CVF Int. Conf. Comput. Vis. (ICCV)},
  pages     = {19729--19739},
  year      = {2023}
}

@inproceedings{qin2024langsplat,
  title     = {LangSplat: 3D Language Gaussian Splatting},
  author    = {Qin, Minghan and Li, Wanhua and Zhou, Jiawei and Wang, Haoqian and Pfister, Hanspeter},
  booktitle = {Proc. IEEE/CVF Conf. Comput. Vis. Pattern Recognit. (CVPR)},
  pages     = {20051--20060},
  year      = {2024}
}

@inproceedings{zhou2024feature3dgs,
  title     = {Feature 3DGS: Supercharging 3D Gaussian Splatting to Enable Distilled Feature Fields},
  author    = {Zhou, Shijie and Chang, Haoran and Jiang, Sicheng and Fan, Zhiwen and Zhu, Zehao and Xu, Dejia and Chari, Pradyumna and You, Suya and Wang, Zhangyang and Kadambi, Achuta},
  booktitle = {Proc. IEEE/CVF Conf. Comput. Vis. Pattern Recognit. (CVPR)},
  pages     = {21676--21685},
  year      = {2024}
}

@inproceedings{shi2024legaussians,
  title     = {Language Embedded 3D Gaussians for Open-Vocabulary Scene Understanding},
  author    = {Shi, Jin-Chuan and Wang, Miao and Duan, Hao-Bin and Guan, Shao-Hua},
  booktitle = {Proc. IEEE/CVF Conf. Comput. Vis. Pattern Recognit. (CVPR)},
  pages     = {5333--5343},
  year      = {2024}
}

@inproceedings{wu2024opengaussian,
  title     = {OpenGaussian: Towards Point-Level 3D Gaussian-Based Open Vocabulary Understanding},
  author    = {Wu, Yanmin and Meng, Jiarui and Li, Haijie and Wu, Chenming and Shi, Yahao and Cheng, Xinhua and Zhao, Chen and Feng, Haocheng and Ding, Errui and Wang, Jingdong and Zhang, Jian},
  booktitle = {Proc. Adv. Neural Inf. Process. Syst. (NeurIPS)},
  year      = {2024}
}

@inproceedings{ye2024gaussiangrouping,
  title     = {Gaussian Grouping: Segment and Edit Anything in 3D Scenes},
  author    = {Ye, Mingqiao and Danelljan, Martin and Yu, Fisher and Ke, Lei},
  booktitle = {Proc. Eur. Conf. Comput. Vis. (ECCV)},
  pages     = {162--179},
  year      = {2024}
}

@inproceedings{cen2025saga,
  title     = {Segment Any 3D Gaussians},
  author    = {Cen, Jiazhong and Fang, Jiemin and Yang, Chen and Xie, Lingxi and Zhang, Xiaopeng and Shen, Wei and Tian, Qi},
  booktitle = {Proc. AAAI Conf. Artif. Intell. (AAAI)},
  year      = {2025}
}

@inproceedings{choi2024clickgaussian,
  title     = {Click-Gaussian: Interactive Segmentation to Any 3D Gaussians},
  author    = {Choi, Seokhun and Song, Hyeonseop and Kim, Jaechul and Kim, Taehyeong and Do, Hoseok},
  booktitle = {Proc. Eur. Conf. Comput. Vis. (ECCV)},
  pages     = {289--305},
  year      = {2024}
}

@inproceedings{zuo2024fmgs,
  title     = {FMGS: Foundation Model Embedded 3D Gaussian Splatting for Holistic 3D Scene Understanding},
  author    = {Zuo, Xingxing and Samangouei, Pouya and Zhou, Yunwen and Di, Yan and Li, Mingyang},
  booktitle = {Proc. IEEE/RSJ Int. Conf. Intell. Robots Syst. (IROS)},
  year      = {2024}
}

@inproceedings{silva2024cgc,
  title     = {Contrastive Gaussian Clustering: Weakly Supervised 3D Scene Segmentation},
  author    = {Silva, Myrna Castillo and Dahaghin, Mahtab and Toso, Matteo and Del Bue, Alessio},
  booktitle = {Proc. Brit. Mach. Vis. Conf. (BMVC)},
  year      = {2024}
}

@inproceedings{radford2021clip,
  title     = {Learning Transferable Visual Models from Natural Language Supervision},
  author    = {Radford, Alec and Kim, Jong Wook and Hallacy, Chris and Ramesh, Aditya and Goh, Gabriel and Agarwal, Sandhini and Sastry, Girish and Askell, Amanda and Mishkin, Pamela and Clark, Jack and Krueger, Gretchen and Sutskever, Ilya},
  booktitle = {Proc. Int. Conf. Mach. Learn. (ICML)},
  pages     = {8748--8763},
  year      = {2021}
}

@inproceedings{zhai2023siglip,
  title     = {Sigmoid Loss for Language Image Pre-Training},
  author    = {Zhai, Xiaohua and Mustafa, Basil and Kolesnikov, Alexander and Beyer, Lucas},
  booktitle = {Proc. IEEE/CVF Int. Conf. Comput. Vis. (ICCV)},
  pages     = {11975--11986},
  year      = {2023}
}

@article{tschannen2025siglip2,
  title     = {SigLIP 2: Multilingual Vision-Language Encoders with Improved Semantic Understanding, Localization, and Dense Features},
  author    = {Tschannen, Michael and Gritsenko, Alexey and Wang, Xiao and Naeem, Muhammad Ferjad and Alabdulmohsin, Ibrahim and Parthasarathy, Nikhil and Evans, Talfan and Beyer, Lucas and Xia, Ye and Mustafa, Basil and H{\'e}naff, Olivier and Harmsen, Jeremiah and Steiner, Andreas and Zhai, Xiaohua},
  journal   = {arXiv preprint arXiv:2502.14786},
  year      = {2025}
}

@inproceedings{vasu2024mobileclip,
  title     = {MobileCLIP: Fast Image-Text Models through Multi-Modal Reinforced Training},
  author    = {Vasu, Pavan Kumar Anasosalu and Pouransari, Hadi and Faghri, Fartash and Vemulapalli, Raviteja and Tuzel, Oncel},
  booktitle = {Proc. IEEE/CVF Conf. Comput. Vis. Pattern Recognit. (CVPR)},
  pages     = {15963--15974},
  year      = {2024}
}

@inproceedings{kirillov2023sam,
  title     = {Segment Anything},
  author    = {Kirillov, Alexander and Mintun, Eric and Ravi, Nikhila and Mao, Hanzi and Rolland, Chloe and Gustafson, Laura and Xiao, Tete and Whitehead, Spencer and Berg, Alexander C. and Lo, Wan-Yen and Doll{\'a}r, Piotr and Girshick, Ross},
  booktitle = {Proc. IEEE/CVF Int. Conf. Comput. Vis. (ICCV)},
  pages     = {4015--4026},
  year      = {2023}
}

@article{zhao2023fastsam,
  title     = {Fast Segment Anything},
  author    = {Zhao, Xu and Ding, Wenchao and An, Yongqi and Du, Yinglong and Yu, Tao and Li, Min and Tang, Ming and Wang, Jinqiao},
  journal   = {arXiv preprint arXiv:2306.12156},
  year      = {2023}
}

@article{zhang2023mobilesam,
  title     = {Faster Segment Anything: Towards Lightweight SAM for Mobile Applications},
  author    = {Zhang, Chaoning and Han, Dongshen and Qiao, Yu and Kim, Jung Uk and Bae, Sung-Ho and Lee, Seungkyu and Hong, Choong Seon},
  journal   = {arXiv preprint arXiv:2306.14289},
  year      = {2023}
}

@inproceedings{cheng2024yoloworld,
  title     = {YOLO-World: Real-Time Open-Vocabulary Object Detection},
  author    = {Cheng, Tianheng and Song, Lin and Ge, Yixiao and Liu, Wenyu and Wang, Xinggang and Shan, Ying},
  booktitle = {Proc. IEEE/CVF Conf. Comput. Vis. Pattern Recognit. (CVPR)},
  pages     = {16901--16911},
  year      = {2024}
}

@inproceedings{suvorov2022lama,
  title     = {Resolution-Robust Large Mask Inpainting with Fourier Convolutions},
  author    = {Suvorov, Roman and Logacheva, Elizaveta and Mashikhin, Anton and Remizova, Anastasia and Ashukha, Arsenii and Silvestrov, Aleksei and Kong, Naejin and Goka, Harshith and Park, Kiwoong and Lempitsky, Victor},
  booktitle = {Proc. IEEE/CVF Winter Conf. Appl. Comput. Vis. (WACV)},
  pages     = {2149--2159},
  year      = {2022}
}

@inproceedings{chen2024gaussianeditor,
  title     = {GaussianEditor: Swift and Controllable 3D Editing with Gaussian Splatting},
  author    = {Chen, Yiwen and Chen, Zilong and Zhang, Chi and Wang, Feng and Yang, Xiaofeng and Wang, Yikai and Cai, Zhongang and Yang, Lei and Liu, Huaping and Lin, Guosheng},
  booktitle = {Proc. IEEE/CVF Conf. Comput. Vis. Pattern Recognit. (CVPR)},
  pages     = {21476--21485},
  year      = {2024}
}

@inproceedings{haque2023in2n,
  title     = {Instruct-NeRF2NeRF: Editing 3D Scenes with Instructions},
  author    = {Haque, Ayaan and Tancik, Matthew and Efros, Alexei A. and Holynski, Aleksander and Kanazawa, Angjoo},
  booktitle = {Proc. IEEE/CVF Int. Conf. Comput. Vis. (ICCV)},
  pages     = {19740--19750},
  year      = {2023}
}

@inproceedings{mirzaei2023spinnerf,
  title     = {SPIn-NeRF: Multiview Segmentation and Perceptual Inpainting with Neural Radiance Fields},
  author    = {Mirzaei, Ashkan and Aumentado-Armstrong, Tristan and Derpanis, Konstantinos G. and Kelly, Jonathan and Brubaker, Marcus A. and Gilitschenski, Igor and Levinshtein, Alex},
  booktitle = {Proc. IEEE/CVF Conf. Comput. Vis. Pattern Recognit. (CVPR)},
  pages     = {20669--20679},
  year      = {2023}
}

@article{liu2024infusion,
  title     = {InFusion: Inpainting 3D Gaussians via Learning Depth Completion from Diffusion Prior},
  author    = {Liu, Zhiheng and Ouyang, Hao and Wang, Qiuyu and Cheng, Ka Leong and Xiao, Jie and Zhu, Kai and Xue, Nan and Liu, Yu and Shen, Yujun and Cao, Yang},
  journal   = {arXiv preprint arXiv:2404.11613},
  year      = {2024}
}

@inproceedings{wu2025aurafusion360,
  title     = {AuraFusion360: Augmented Unseen Region Alignment for Reference-Based 360$^\circ$ Unbounded Scene Inpainting},
  author    = {Wu, Chung-Ho and Chen, Yang-Jung and Chen, Ying-Huan and Lee, Jie-Ying and Ke, Bo-Hsu and Mu, Chun-Wei and Huang, Yi-Chuan and Lin, Chin-Yang and Tsai, Min-Hung and Liu, Yu-Lun},
  booktitle = {Proc. IEEE/CVF Conf. Comput. Vis. Pattern Recognit. (CVPR)},
  year      = {2025}
}

@inproceedings{li2021pcl,
  title     = {Prototypical Contrastive Learning of Unsupervised Representations},
  author    = {Li, Junnan and Zhou, Pan and Xiong, Caiming and Hoi, Steven C. H.},
  booktitle = {Proc. Int. Conf. Learn. Represent. (ICLR)},
  year      = {2021}
}

@inproceedings{krahenbuhl2011densecrf,
  title     = {Efficient Inference in Fully Connected CRFs with Gaussian Edge Potentials},
  author    = {Kr{\"a}henb{\"u}hl, Philipp and Koltun, Vladlen},
  booktitle = {Proc. Adv. Neural Inf. Process. Syst. (NeurIPS)},
  pages     = {109--117},
  year      = {2011}
}

@article{straub2019replica,
  title     = {The Replica Dataset: A Digital Replica of Indoor Spaces},
  author    = {Straub, Julian and Whelan, Thomas and Ma, Lingni and Chen, Yufan and Wijmans, Erik and Green, Simon and Engel, Jakob J. and Mur-Artal, Raul and Ren, Carl and Verma, Shobhit and Clarkson, Anton and Yan, Mingfei and Budge, Brian and Yan, Yajie and Pan, Xiaqing and Yon, June and Zou, Yuyang and Leon, Kimberly and Carter, Nigel and Briales, Jesus and Gillingham, Tyler and Mueggler, Elias and Pesqueira, Luis and Savva, Manolis and Batra, Dhruv and Strasdat, Hauke M. and De Nardi, Renzo and Goesele, Michael and Lovegrove, Steven and Newcombe, Richard},
  journal   = {arXiv preprint arXiv:1906.05797},
  year      = {2019}
}

@inproceedings{yeshwanth2023scannetpp,
  author    = {Yeshwanth, Chandan and Liu, Yueh-Cheng and Nie{\ss}ner, Matthias and Dai, Angela},
  title     = {ScanNet++: A High-Fidelity Dataset of 3D Indoor Scenes},
  booktitle = {Proc. IEEE/CVF Int. Conf. Comput. Vis. (ICCV)},
  pages     = {12--22},
  year      = {2023}
}

\end{document}